\documentclass[acmsmall,nonacm]{acmart}

\usepackage{amsmath}
\usepackage{booktabs}		% high-quality tables
\usepackage{graphicx}
\usepackage{xspace}
\usepackage{amsfonts}		% blackboard math symbols etc.
\usepackage[shortlabels,inline]{enumitem}	% enables optional formatting parameters for list environments
\usepackage[subrefformat=parens]{subcaption}		% don't use subfig or (even worse) subfigure, both of them are outdated (https://tex.stackexchange.com/questions/13625/subcaption-vs-subfig-best-package-for-referencing-a-subfigure)
\usepackage{siunitx}		% \DeclareSIUnit etc.
\usepackage{acronym}		% consistent abbreviation handling, \acrodef etc.

\usepackage{multirow}
\usepackage{nicefrac}       % compact symbols for 1/2, etc.
\usepackage{algorithm}
\usepackage{algpseudocode}
\usepackage{makecell}		% tabular column heads and multilined cells
\usepackage{pifont}			% Symbol and Dingbats fonts
\usepackage[capitalise]{cleveref}		% \cref, ... [capitalise,noabbrev]

\graphicspath{{./figures/}}

\newcommand*{\symcheck}[1]{#1}
\newcommand*{\ifsavespace}[2]{#1}

\newlength{\fakeparsep}
\newcommand{\fakepar}[1]{\vspace{\fakeparsep}\noindent\textbf{#1.}}

\newcommand{\capt}[1]{\mdseries{\textit{#1}}}

\crefname{section}{Sec.}{Secs.}
\Crefname{section}{Section}{Sections}
\crefname{figure}{Fig.}{Figs.}
\Crefname{figure}{Figure}{Figures}
\newcommand*{\eg}{e.g.,\xspace}
\newcommand*{\ie}{i.e.,\xspace}

\DeclareSIUnit{\belmilliwatt}{Bm}
\DeclareSIUnit{\dBm}{\deci\belmilliwatt}

\newcommand*{\name}{\textsc{Reflact}\xspace}
\acrodef{name}[\name]{\symcheck{Resilient Embedded Federated Learning Architecture with Consistent Training}}	% or Robust ...
\acused{name}
\newcommand*{\flname}{\name}

\acrodef{mixeragg}[highest $M$ out of $N$ consensus]{highest $M$ out of $N$ consensus}
\acused{mixeragg}
\acrodef{knc}[MNC]{highest $M$ out of $N$ consensus}
\acrodefindefinite{knc}{an}{a}
\acrodefplural{knc}[MNC]{Highest $M$ out of $N$ Consensus}	% used for headlines etc.
\acrodef{comm-name}[\textsc{iXdra}]{Integrated X-to-all with Distributed Role Agreement}	% Ressource Assignment / Allocation
\acrodefindefinite{comm-name}{an}{an}
\acrodef{axtra}[Axtra]{Allocated X-to-All Transmission Architecture}

\newcommand*{\nTx}{\ensuremath{\symcheck{m}}\xspace}
\newcommand*{\nRx}{\ensuremath{\symcheck{n}}\xspace}

\acrodef{x-to-all}[\nTx-to-all]{m-to-all}	\acused{x-to-all}	% whatever-to-all, e.g. Mixer
\acrodefindefinite{x-to-all}{an}{an}
\acrodef{some-to-all}[some-to-all]{some-to-all}	\acused{some-to-all}
\acrodef{x-to-y}[\nTx-to-\nRx]{m-to-n} 	\acused{x-to-y}

\acrodef{lfa}[PGR]{Periodic Global Reanchoring}
\acrodef{mixer}[Mixer]{Mixer} \acused{mixer}
\acrodef{rlnc}[RLNC]{Random Linear Network Coding}
\acrodef{synctrans}[STX]{Syn\-chro\-nous Trans\-mis\-sions}
\acrodef{nn}[NN]{Neural Network}
\acrodef{butler}[\textsc{Butler}]{} \acused{butler}
\acrodef{wpaxos}[W-Paxos]{Wireless Paxos}
\acrodef{iv}[IV]{InfoVector}
\acrodef{civ}[CIV]{Chaos in \acs{iv}}
\acrodef{p2p}[p2p]{peer-to-peer}

\newcommand*{\nNodes}{\ensuremath{\symcheck{N}}\xspace}
\newcommand*{\iNode}{\ensuremath{\symcheck{i}}\xspace}
\newcommand*{\nSelectedDevs}{\nTx}
\newcommand*{\nSelectedNodes}{\nSelectedDevs}	% alias for \nSelectedDevs
\newcommand*{\iRound}{\ensuremath{\symcheck{k}}\xspace}
\newcommand*{\nMixerMessages}{\ensuremath{\symcheck{B}}\xspace}
\newcommand*{\sMixerMessageSize}{\ensuremath{\symcheck{S}}\xspace}
\newcommand*{\sMixerColExitSlot}{\ensuremath{\symcheck{C}}\xspace}
\newcommand*{\plfa}{\ensuremath{\symcheck{K}}\xspace}
\NewDocumentCommand{\sPrio}{O{\iNode}O{\iRound}}{\ensuremath{\symcheck{g}\IfNoValueF{#1}{_{#1}}\IfNoValueF{#2}{(#2)}}\xspace}

\acrodef{ble}[BLE]{Bluetooth Low Energy}
\acrodef{cfl}[\acl{cfl}]{server\--based \ac{fl}}	\acused{cfl}	% c = centralized
\acrodef{cps}[CPS]{Cyber-Physical Systems}
\acrodef{dfl}[DFL]{de\-cen\-tral\-ized \ac{fl}}
\acrodef{fl}[FL]{Federated Learning}
\acrodef{i2c}[I${}^2$C]{I${}^2$C}	\acused{i2c}
\acrodef{iid}[i.i.d.]{independent and identically distributed}
\acrodef{non-iid}[\acl{non-iid}]{non\nobreakdashes-\ac{iid}}	\acused{non-iid}
\acrodef{iot}[IoT]{Internet of Things}
\acrodef{mcu}[MCU]{mic\-ro\-con\-trol\-ler unit}
\acrodef{ml}[ML]{Machine Learning}	\acrodefindefinite{ml}{an}{a}
\acrodef{ram}[RAM]{Random Access Memory}
\acused{ram}
\acrodef{soc}[SoC]{System on Chip}
\acrodef{uart}[UART]{UART}	\acused{uart}
\acrodef{wifi}[Wi-Fi]{Wi-Fi}	\acused{wifi}
\acrodef{soa}[\acl{soa}]{state-of-the-art}			\acused{soa}
\acrodef{rng}[\acl{rng}]{ran\-dom num\-ber gen\-er\-a\-tor}	\acused{rng}
\newcommand{\dataset}[1]{\mathcal{D}_{#1}}
\newcommand{\oldparams}[2]{\theta_{#1}(#2)}
\newcommand{\newparams}[2]{\tilde{\theta}_{#1}(#2)}
\newcommand{\newparamsquant}[2]{\hat{\theta}_{#1}(#2)}

\definecolor{mycolora}{RGB}{31, 119, 180}
\definecolor{mycolorb}{RGB}{174, 199, 232}
\definecolor{mycolorc}{RGB}{255, 127, 14}
\definecolor{mycolord}{RGB}{255, 187, 120}
\definecolor{mycolore}{RGB}{44, 160, 44}
\definecolor{mycolorf}{RGB}{152, 223, 138}
\definecolor{mycolorg}{RGB}{214, 39, 40}
\definecolor{mycolorh}{RGB}{255, 152, 150}
\definecolor{mycolori}{RGB}{148, 103, 189}
\definecolor{mycolorj}{RGB}{197, 176, 213}
\definecolor{mycolork}{RGB}{140, 86, 75}
\definecolor{mycolorl}{RGB}{196, 156, 148}
\definecolor{mycolorm}{RGB}{227, 119, 194}
\definecolor{mycolorn}{RGB}{247, 182, 210}
\definecolor{mycoloro}{RGB}{127, 127, 127}
\definecolor{mycolorp}{RGB}{199, 199, 199}
\definecolor{mycolorq}{RGB}{188, 189, 34}
\definecolor{mycolorr}{RGB}{219, 219, 141}
\definecolor{mycolors}{RGB}{23, 190, 207}
\definecolor{mycolort}{RGB}{158, 218, 229}

\definecolor{darkgreen}{RGB}{34, 139, 34}
\definecolor{darkblue}{RGB}{0, 0, 192}

\newcommand{\revision}[1]{#1}% {{\color{darkblue}#1}}

\begin{document}

\title[\name: Resilient Decentralized Federated Learning in Wireless Mesh Networks]{\name: Resilient Decentralized Federated Learning for Embedded Intelligence in Wireless Mesh Networks}

\author{Alexander Gräfe}
\authornote{Alexander Gräfe and Carsten Herrmann contributed equally to this research.}
\email{alexander.graefe@dsme.rwth-aachen.de}
\affiliation{%
  \institution{Institute for Data Science in Mechanical Engineering, RWTH Aachen University}
  \city{Aachen}
  \country{Germany}
}

\author{Carsten Herrmann}
\authornotemark[1]
\email{carsten.herrmann@tu-darmstadt.de}
\affiliation{%
  \institution{Networked Embedded Systems Lab, TU Darmstadt}
  \city{Darmstadt}
  \country{Germany}
}

\author{Marco Zimmerling}
\email{marco.zimmerling@tu-darmstadt.de}
\affiliation{%
  \institution{Networked Embedded Systems Lab, TU Darmstadt}
  \city{Darmstadt}
  \country{Germany}
}

\author{Sebastian Trimpe}
\email{trimpe@dsme.rwth-aachen.de}
\affiliation{%
  \institution{Institute for Data Science in Mechanical Engineering, RWTH Aachen University}
  \city{Aachen}
  \country{Germany}
}

\renewcommand{\shortauthors}{Gräfe et al.}

\begin{abstract}
\Ac{fl} enables privacy-preserving collaborative machine learning, %
which is essential for many \acs{iot} and \acs{cps} applications like healthcare, wildlife monitoring, and disaster recovery.
Unfortunately, %
existing \ac{fl} methods fall short of addressing fault tolerance and compatibility with ultra-low-power devices in wireless mesh networks, both important properties for such applications.
This paper presents \acs{name}, a solution that enables privacy-preserving \emph{and} fault-tolerant \ac{fl} in low-power wireless mesh networks.
Its key idea is to transfer methods from centralized \ac{fl} to \acl{dfl} settings to unleash the learning performance of advanced server-oriented techniques on ultra-low-power devices, while supporting server-less multi-hop networks with high redundancy and no single point of failure.
As a co-design approach, \acs{name} combines a novel communication protocol tailored to the needs of such advanced \acl{dfl} with suitably adapted and enhanced \ac{fl} methods addressing key constraints of low-power wireless systems.
We validate this approach with the first hardware implementation of resilient embedded \acl{dfl} at scale, deploying \ac{name} across 48 ultra-low-power devices in an eight-hop network.
Our results demonstrate that fault-tolerant, privacy-preserving \acl{dfl} via \ac{name} can successfully achieve server-level performance and integrity.

\end{abstract}

\maketitle

\section{Introduction} %
\label{sec:introduction}

In recent years, \ac{ml} has become vital for processing sensor data in \ac{cps} and the \ac{iot}~\cite{mohammadi2018deep, fei2019cps, liang2019machine, olowononi2020resilient, javaid2022artificial, atat2018big}.
Applications range from forecasting energy demand in smart grids~\cite{gong2022load, almihat2022energy} and coordinating drone swarms for emergency response
and disaster recovery~\cite{bushnaq2022,erdelj2017} to monitoring wildlife populations with acoustic sensor networks~\cite{bruggemann2025} and improving diagnosis and therapy in healthcare~\cite{chakraborty2024machine, an2023comprehensive}.
Many of these systems rely on embedded devices deployed close to people, for example, in hospitals where wearables support continuous monitoring and interventions, such as kangaroo mother care~\cite{shao2024joey}.

These applications share three critical characteristics:
\begin{enumerate}[label=(\roman*)] %
	\item \emph{Strict privacy requirements.}
	The generated sensor data contains sensitive information, such as
        individual energy consumption patterns, voice recordings, or
        personal health data. Raw data, therefore, must remain on each device and cannot be shared.
    \item \emph{Ultra-low-power devices in wireless mesh networks.}
    \revision{
    	In many applications, devices are mounted on humans, animals, drones, or other weight-sensitive mobile carriers.
    	Consequently, the devices are based on low-power \acp{mcu} to minimize battery weight or to maximize lifetime. %
    	Devices of this kind have limited compute power and memory and are restricted to low-power radios with limited transmission range and bandwidth, such as IEEE~802.15.4 or \ac{ble}. %
    	On the other hand, smart healthcare, drone-supported disaster monitoring, %
    	or wildlife tracking can require extensive areal coverage from large buildings up to city districts or ecosystem habitats.
    	To enable reliable and cost-effective operation in such scenarios, self-organizing multi-hop wireless %
    	communication is of great interest~\cite{laneman04, baumann2020wireless, bruggemann2025, arafat2020routing,grafe2025dmpc}.
    }
    \item \emph{Need for fault-tolerant learning.}
        In critical domains and harsh environments, learning must continue despite device or communication failures and must not depend on a single gateway, access point, or base station. If such %
        a node is present, its failure or temporary disconnection should not halt the learning process.
\end{enumerate}
These characteristics make \ac{ml} in \ac{iot} and \ac{cps} applications particularly challenging.
The predominant approach to satisfying strict privacy requirements is \acf{fl}.
However, existing \ac{fl} systems fail to jointly support ultra-low-power devices and fault tolerance.
Many solutions rely on high-power hardware such as Raspberry Pis, Nvidia Jetson boards, or smartphones~\cite{gao2020end, zeng2021mercury, shin2024effective, tam2024fedhybrid, fan2024behave}, which is incompatible with the applications of interest.
In contrast, \ac{fl} frameworks specifically targeting ultra-low-power devices~\cite{kopparapu2021tinyfedtl, kopparapu2022tinyfedtl,wulfert2023tinyfl,llisterri2022device,grau2021device} exclusively adopt a server-based architecture, which hinders scalability and introduces a single point of failure.
Fault-tolerant learning in this setting thus requires \acf{dfl}, but only two \ac{mcu}-based \ac{dfl} systems have been demonstrated so far.
The first~\cite{wulfert2023adaptive} relies on high-power, single-hop \ac{wifi} communication and gossip-based training, which leads to severe model drift and reduced training accuracy, as we show in~\cref{sec:experiments:gossip-vs-x-to-all}.
The second approach~\cite{gimenez2023embedded} builds on an inefficient LoRa communication method that does not scale beyond three devices and a single hop.
In summary, \emph{there is currently no effective solution for privacy-preserving, fault-tolerant learning on ultra-low-power devices connected via %
wireless mesh networks.}

\begin{figure}[t]
    \centering
    \vspace{0.0em}
    \includegraphics[width=0.7\linewidth]{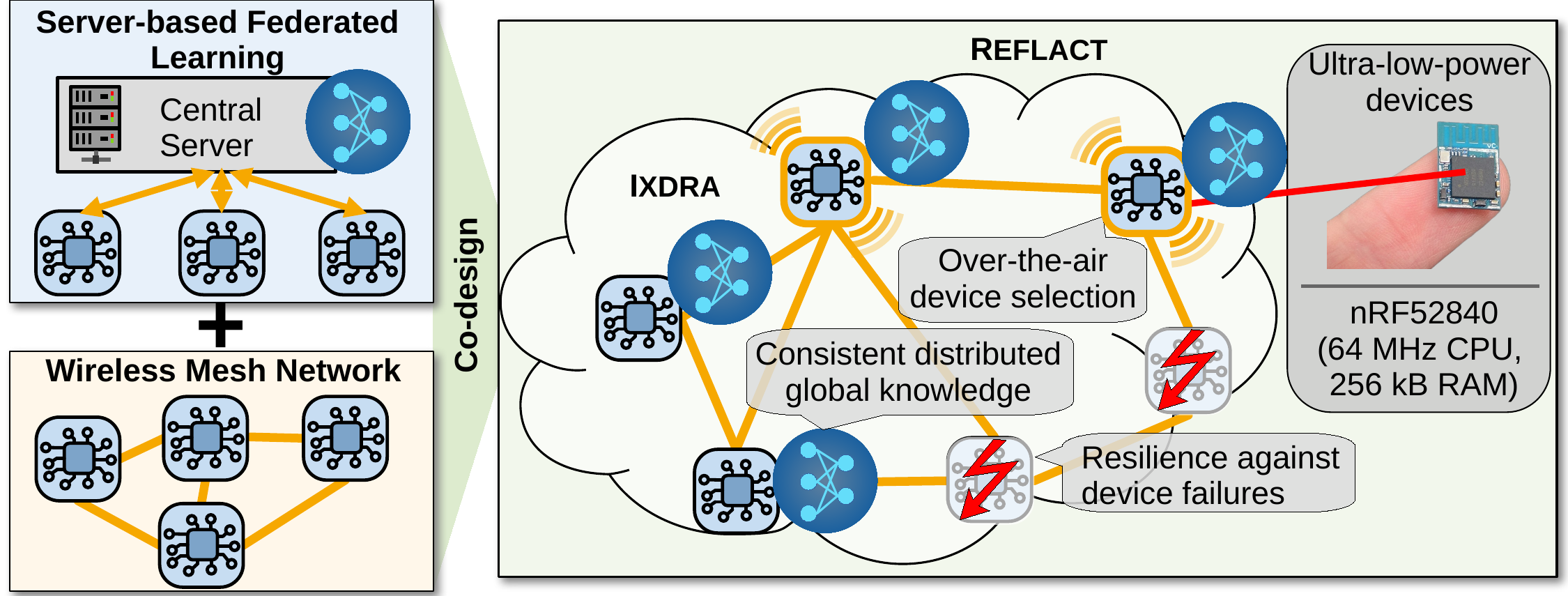}
    \caption{Core idea of \ac{name}.
            \capt{%
    		\name facilitates the adoption of server-based Federated Learning methods in decentralized %
    		settings based on wireless mesh networks.
    		\ifsavespace{}{Our co-design approach incorporates a novel communication protocol called \acs{comm-name}, which enables efficient \ac{x-to-all} broadcasting of model updates together with coordinated distributed device selection. %
    		This allows all devices to maintain a consistent perspective on the global training state while ensuring resource efficiency and scalability.
    		\name is resistant against device failures and considerable message loss.}
    }}
    \label{fig:approach}
\end{figure}

\fakepar{Contributions}
To close this gap, we present \name (\acl{name}).
\name is the first \ac{dfl} system that can run advanced server-based \ac{fl} algorithms, such as FedOpt~\cite{reddi2020adaptive} and AdaFed\-Adam~\cite{ju2024accelerating}, in a fully decentralized way on tiny \acp{mcu}.
It scales to multi-hop networks with hundreds of devices, %
maintains high learning accuracy despite significant message loss, and tolerates failures of up to half of the network. %
This enables a broad class of \ac{cps} and \ac{iot} applications to benefit from privacy-preserving, fault-tolerant \ac{ml} on wireless low-power devices.

\name builds on a careful co-design of \ac{fl} %
and low-power wireless communication (\cref{fig:approach}).
At its core is \acs{comm-name}, a novel wireless protocol that caters to the communication needs of \ac{fl} algorithms, while our \ac{ml} layer addresses key constraints of low-power wireless systems, such as message loss and limited bandwidth and memory, through a combination of new and adaptations of existing \ac{fl} techniques.

As shown in \cref{fig:approach}, the \ac{x-to-all} communication pattern provided by \acs{comm-name} ensures that all devices in \name maintain a globally consistent view of the training state, similar to a central server's knowledge %
in \ac{cfl}.
To scale to many devices under bandwidth, energy, and memory constraints, \acs{comm-name} allows the \ac{ml} layer to select, on the fly, only a subset of the devices for each training step in a flexible, globally consistent, and fully distributed fashion.
The device selection mechanism is tightly integrated with the model exchange and therefore incurs no additional communication overhead.
We further propose \acl{lfa}, a new \ac{ml} technique that modifies the \ac{fl} model aggregation step to increase \name's robustness to message loss.
Overall, our co-design avoids any single point of failure, making \name highly resilient to device failures.

We implement \name on nRF52840 devices, each featuring a \qty{64}{\mega\hertz} Arm Cortex-M4F core, \qty{256}{\kibi\byte} \ac{ram}, and a \ac{ble} radio.
Using experiments on a 48-node multi-hop testbed~\cite{schuss17competition}, we demonstrate the first embedded \ac{dfl} system at this scale.
Our results show that \name{} consistently achieves server-grade \ac{fl} accuracy and significantly outperforms state-of-the-art embedded \ac{dfl} solutions~\cite{wulfert2023adaptive,gimenez2023embedded}.
Thanks to its distributed device-selection mechanism, \name scales efficiently to many devices: selecting  only \qty{4}{\percent} of the devices in each training step reduces per-device memory usage by \SI{78}{\percent}, communication latency by \SI{89}{\percent}, and energy consumption by \SI{93}{\percent}.
We further demonstrate that \name remains robust during message losses and device failures.

To summarize, this work contributes
\begin{itemize}
	\item \name{}, a new %
	architecture enabling privacy-pre\-serv\-ing and fault-tol\-er\-ant \ac{ml} with server-level performance in ultra-low-power wireless mesh networks.
	\item The first real hardware implementation of embedded \ac{dfl} on 48 devices in a server-less %
	multi-hop network.
	\item Experiments demonstrating \name's high performance and superiority over existing embedded \ac{dfl} solutions as well as its robustness against %
	device failures and message loss.
\end{itemize}

\section{Background and Related Work}
\label{sec:background}

This section formalizes the problem (\cref{sec:background:problem-statement}) and introduces \ac{fl} (\cref{sec:background:federated-learning}).
While no existing work offers a complete solution for our problem, we discuss approaches that address related aspects in \cref{sec:related-work:fl,sec:related-work:comm}.

\subsection{Problem Statement}
\label{sec:background:problem-statement}

\fakepar{Hardware Setting}
We consider a network of \nNodes embedded devices, which are build upon ultra-low-power \acp{mcu} with substantially limited computing power and memory\ifsavespace{}{ (\eg the nRF52840~\ac{mcu} used in our experiments integrates an Arm Cortex-M4F core running at \qty{64}{\mega\hertz} and \qty{256}{\kibi\byte} \ac{ram})}.
Each device is equipped with a low-power wireless radio transceiver with accordingly limited communication bandwidth\ifsavespace{}{ (\eg the nRF52840 integrates a \ac{ble} transceiver with a maximum bitrate of \qty{2}{\mega\bit/\second})}.

\fakepar{Communication Setting}
As \cref{sec:introduction} outlined, we aim to %
enable learning in dynamic wireless mesh networks.
Devices exchange data using multi-hop %
communication without a central base station.
Environmental changes and device mobility\ifsavespace{}{, such as in drone swarms~\cite{arafat2020routing,grafe2025dmpc},} cause fluctuating links and continuous changes in network topology.
Moreover, message loss, inevitable to wireless communication, is a crucial aspect of our problem setting.

\fakepar{Privacy Setting} \revision{We assume that training data includes privacy-sensitive information and must remain local.
As we focus %
on enabling \emph{general} \ac{fl} in ultra-low-power wireless mesh networks, \ie enabling distributed execution of \emph{arbitrary} server-based methods, we do not explicitly address %
other privacy threats such as gradient inversion attacks~\cite{zhu2019deep, huang2021evaluating, hatamizadeh2023gradient, geng2023improved, zhou2025adversarial}
because our framework %
can readily integrate standard defenses such as gradient perturbation~\cite{zhu2019deep}, input mixing~\cite{huang2020instahide}, or representation perturbation~\cite{sun2021soteria}.
}

\fakepar{\ac{fl} Setting}
We follow the standard \ac{fl} framework from~\cite{acar2021federated, reddi2020adaptive, ju2024accelerating, mcmahan2017fedavg, chen2021communication}.
Each device \iNode holds local training data $\mathcal{D}_{\iNode}$, typically non-\ac{iid} across devices.
\ifsavespace{}{
	For example, wearable sensors in a smart hospital measure data from different patients, and data distributions vary across patients.
}
Our goal is to train a model $y = f_\theta(x)$ using data from all devices without sharing the latter between devices.
Here, $f$ is the model (e.g., \iac{nn}), $\theta$ its parameters (called weights), $x$ the input and $y$ the output.
Devices collaboratively optimize $\theta$ to minimize global loss $L(\theta) = \sum_{\iNode=1}^{\nNodes}\sum_{(x,y)\in\mathcal{D}_{\iNode}}l(f_{\theta}(x),y)$, %
with $l$ as a suitable loss function (e.g., mean squared error or cross-entropy~\cite{bishop2024deeplearning}).

\fakepar{Problem Statement}
The task of \name is to provide \ifsavespace{a \acf{dfl} training method for model~$f_\theta$ on }{a method that can train the model~$f_\theta$, \ie minimize the global loss~$L$, %
in a \acf{dfl} fashion on %
}%
\emph{ultra-low-power} devices communicating over a \emph{wireless mesh} network, while tackling all the related challenges, %
namely
\begin{enumerate*}[label=(\roman*), itemjoin={{, }}, itemjoin*={{, and }}]
	\item %
	massive resource constraints (computing power, memory) and restricted communication bandwidth
	\item %
	difficulties of consistent distributed device selection (\cref{sec:background:federated-learning})
	\item %
	\ifsavespace{}{effects of} \ac{non-iid} training data %
	\item %
	unreliable wireless communication
	\item %
	network dynamics and node faults.
\end{enumerate*}

\subsection{Federated Learning}\label{sec:background:federated-learning}
\ac{fl} is \iac{ml} method that preserves privacy.
This section provides a brief introduction to \ac{fl} and its practical challenges. %

\fakepar{Overview}
\Ac{fl} operates in rounds where each device $i$ trains the model $f_\theta$ on its local data $\mathcal{D}_i$.
After training, some or all devices share their models and aggregate them.
The aggregation step %
combines individual model weights into a single updated model. %
Aggregation methods vary from simple averaging (FedAvg)~\cite{mcmahan2017fedavg} to treating weight changes as "gradients" for updates using ADAM~\cite{reddi2020adaptive,ju2024accelerating}.
Thus, \ac{fl} enables privacy by training the model on all data without sharing $\mathcal{D}_i$~\cite{khan2021federated, mcmahan2017fedavg}.

\fakepar{Device Selection}
\ifsavespace{}{Device selection is crucial in \ac{fl} alongside aggregation.}
Each \ac{fl} \ifsavespace{}{training} round involves selecting a subset of \nTx devices for local training and model aggregation to reduce communication bandwidth~\cite[Ch. 6.2.2]{Liang_Jin_Ye_Li_2025} and memory usage (\cref{sec:experiments:resource-consumption}) by limiting the number of transmitted and stored updates.
To counteract the impact of fewer participating devices on learning performance, various selection strategies exist.
Some studies use random selection \cite{mcmahan2017fedavg, reddi2020adaptive, reisizadeh2020fedpaq}, while others prioritize devices based on metrics like parameter change magnitude \cite{he2023asymptotic}, local loss \cite{lai2021oort, cao2022birds}, local gradient \cite{zeng2021mercury}, or combining resource availability and accuracy \cite{lai2021oort, chen2021communication}.
Metric based approaches %
collect the priority metric from all $\nNodes$ devices and select the $\nTx$ devices with the highest value.

\fakepar{\Acl{cfl} versus \Acl{dfl} (\acs{dfl})}
Depending on the location of aggregation and device selection, we differentiate between \ac{cfl} and \ac{dfl}.
\Acl{cfl} employs a central server to coordinate training.
The server selects devices for local training, aggregates their models, and distributes the result back to all devices.
Note that \ac{cfl} lacks fault tolerance. The server is a single point of failure that halts learning if it fails.

\Ac{dfl}~\cite{beltran2023decentralized} shifts model aggregation from the server to the devices to enhance redundancy.
However, this introduces new challenges.
The prevalent \ac{dfl} approach involves random neighbor-to-neighbor communication called %
gossiping~\cite{wulfert2023adaptive}, which leads to different aggregation results on different devices, especially under \ac{non-iid} data.
This \emph{model drift} significantly impedes training performance, %
as \cref{sec:experiments:gossip-vs-x-to-all} demonstrates.
Accordingly, \ac{dfl} solutions require "...-to-all" communication for consistent aggregation.
However, straightforward all-to-all communication is impractical due to extreme communication %
and
memory demands. %

Flexible \ac{x-to-all} communication enhances scalability, but requires a device selection algorithm.
Unlike \ac{cfl}, where the server manages selection centrally, \ac{dfl} needs a distributed approach, posing challenges like minimizing communication overhead %
and achieving a globally consistent selection %
despite unreliable communication and message loss.
Inconsistencies can lead to resource misallocation and collisions.
Naive all-to-all metric exchange~\cite{gimenez2023embedded} struggles with scalability and handling missing metrics\ifsavespace{.}{, even one device outage can stall the system.}
Thus, consistent distributed device selection remains an open challenge.

\fakepar{Message Loss in \ac{fl}}
Message loss has two effects.
First, infrequent updates from devices with higher loss rates \emph{bias} the global model toward data from devices with more stable connections.
Various approaches have been suggested to mitigate this issue, such as device selection, delayed aggregation, and adjusting aggregation weights~\cite{ye2022decentralized, mao2023safari, zheng2023federated, salehi2021federated, zhang2020federated, li2022fairness, zhao2024client, wang2024robust}.
These methods, designed to avoid \emph{bias}\ifsavespace{}{ in \ac{cfl}}, are orthogonal to our work and can be seamlessly integrated into \name{}.
In \ac{dfl}, however, message loss has a second effect, which is not addressed by these methods.
It effectively turns \ac{x-to-all} into \ac{x-to-y} communication, which, as gossiping, results in inconsistent aggregation and \emph{model drift}, significantly reducing accuracy as we show in \cref{sec:experiment:messageloss}. %

\subsection{Existing Embedded \texorpdfstring{\ac{fl}}{FL} Solutions}
\label{sec:related-work:fl}

\ifsavespace{}{Real-world implementations are vital for assessing \ac{fl} methods' feasibility.}
Despite numerous \ac{fl} studies, few have realized \ac{fl} on embedded devices.
We categorize them by communication technology, excluding high-power hardware like Raspberry Pis, Nvidia Jetsons, or smartphones~\cite{gao2020end, zeng2021mercury, shin2024effective, tam2024fedhybrid, fan2024behave}, as \name{} targets underexplored ultra-low-power applications.

The first group employs wired communication, implementing \ac{fl} on \acp{mcu} connected via \ac{uart} or \ac{i2c}, all utilizing \ac{cfl}~\cite{kopparapu2021tinyfedtl, kopparapu2022tinyfedtl,wulfert2023tinyfl,llisterri2022device,grau2021device}. %
\ifsavespace{}{The server role is fulfilled by either an \ac{mcu}~\cite{wulfert2023tinyfl} or a laptop~\cite{kopparapu2021tinyfedtl, kopparapu2022tinyfedtl, grau2021device, llisterri2022device}.}
Although these methods successfully deploy \ac{fl} on \acp{mcu}, the reliance on wired connections restricts the flexibility essential for a wide range of emerging applications targeted by \name{}.
Moreover, dependence on a %
central device introduces a single point of failure.

The second group uses high-power wireless communication.
\cite{wulfert2023adaptive} is currently the only approach in this category and demonstrates \ac{dfl} on up to ten ESP32 \acp{mcu} via single-hop \ac{wifi} ad-hoc networks with gossip learning.
This decentralized system %
shows \ac{dfl}'s feasibility on resource-constrained \acp{mcu}.
But unlike \name{}, its gossip learning approach faces critical model drift issues (\cref{sec:background:federated-learning}) without addressing them and lacks coordinated, consistent metric-based device selection.
Moreover, the evaluation in \cite{wulfert2023adaptive} ignores %
communication efficiency (e.g., performance, single-hop vs. multi-hop) and resilience.
Moreover, ESP32's \ac{wifi} consumes over ten times more power than our nRF52840 \ac{ble} solution, making it unsuitable for ultra-low-power applications.

The third group uses low-power wireless communication, with \cite{gimenez2023embedded} as the sole example implementing \ac{dfl} over a LoRa network.
Though LoRaWAN supports mesh networking, it is based on peer-to-peer communication, scaling poorly for the one-to-all and all-to-one communication patterns required by \cite{gimenez2023embedded}'s \ac{fl} approach.
This, together with LoRa's very limited bandwidth, which is $10\times$--$1000\times$ lower than the bandwidth of \ac{ble} used in our work, restricts implementation to just three devices, providing no insight into scalability or mesh performance\ifsavespace{}{---unlike \name{}'s evaluation in a real mesh network of 48 devices}.
\ifsavespace{}{Additionally, unlike \name{}, the method in \cite{gimenez2023embedded} does not address \ac{non-iid} data.}

\revision{
	In summary, existing embedded \ac{fl} solutions fail to scale \ac{dfl} on ultra-low-power \acp{mcu} beyond single-hop communication and a handful of devices.
	In contrast, we demonstrate that \ac{name} enables \ac{dfl} on a large testbed with %
	multi-hop communication across 48 devices (five times the scale of previous setups) while enabling consistent fault-tolerant device selection and providing a general ability to adopt server-oriented methods in a decentralized setting (\eg to address gradient inversion attacks).
}

\subsection{Efficient Broadcasting and Agreement in Wireless Mesh Networks} %
\label{sec:related-work:comm}

A central element of \ac{name} is \ac{comm-name}, our novel \ac{x-to-all} protocol with device selection.
This section examines related works concerning key aspects of \ac{comm-name}, specifically \ac{x-to-all} communication and consensus within mesh networks.

\fakepar{\Acl{x-to-all} Data Broadcasting}
\sloppy{In low-power wireless mesh networks, flooding consistently outperforms routing for \ac{x-to-all} broadcasting.}
The most efficient flooding protocols are based on synchronous transmissions with a comprehensive survey available in~\cite{zimmerling2020}.
Given \ac{dfl}'s need for numerous message exchanges per round, protocols tailored to this use case are particularly relevant.
Theoretically, \ac{rlnc}-based gossiping achieves optimal performance scaling~\cite{haeupler2016}.
\Ac{mixer}~\cite{Mixer} is the first to realize these benefits in real-world low-power deployments.

\fakepar{Agreement and Consensus}
Our \acs{knc} mechanism for device selection (\cref{sec:design:device-selection}) draws inspiration from event-triggered control~\cite{mager2022predictivetriggering} and consensus protocols for wireless mesh networks~\cite{alnahas2017a2,poirot2019paxos,biri2023hydra}, all based on Chaos~\cite{landsiedel2013chaos}. Although Chaos provides efficient in-network data aggregation, it lacks guarantees.
It cannot ensure that all devices have the same (final) result at the end of a round\ifsavespace{}{, and the user is unable to distinguish if a missing progress flag follows from unreliable communication or a completely failing node}.
\cite{mager2022predictivetriggering} extends \ac{mixer} packets for Chaos-based device selection within a \ac{mixer} round, avoiding independent Chaos rounds.
\ifsavespace{%
	However, with their mechanism
}{%
	To avoid conflicting device selections due to incomplete priority lists at individual nodes, \cite{mager2022predictivetriggering} implements a very cautious policy in which nodes refrain from allocating any \ac{mixer} message slots if any progress flags remained zero.
	In consequence,
}%
communication breaks if a node fails, which is not acceptable for a fault-tolerant system.
Increased packet size also causes overhead and would slow down communication in \name.
Based upon Chaos, $A^2$~\cite{alnahas2017a2} uses 2-Phase or 3-Phase Commit for agreement but is not fault-tolerant and may block or lead to inconsistencies upon device failure.
It uses explicit node membership management, which is unsuitable for dynamic \ac{dfl} networks with long-lasting training phases.
The same reason disqualifies Hydra~\cite{biri2023hydra}, a distributed protocol for concurrent coordination.
\ifsavespace{%
	Hydra moreover relies on slowly changing traffic demands, which would add severe constraints for device selection strategies.
}{%
	Hydra is inherently fault-tolerant, but also relies on membership management and moreover on slowly changing traffic demands.
	Amongst others, successive traffic schedules are required to be ``compatible'', which would add severe constraints for device selection strategies.
}%
\Ac{wpaxos}~\cite{poirot2019paxos} suits our consensus sub-problem but does not address list collection, and the available implementation lacks support for \ac{ble} and complex value formats like variable-length lists.

Our \acs{knc} mechanism presented in \cref{sec:design:device-selection} integrates list collection with Paxos' logic into a self-contained zero-cost add-on, whose tight integration with \ac{mixer}'s \ac{rlnc} core in our novel \acs{comm-name} system %
causes no communication overhead and avoids the need for any additional consensus protocol.

\begin{figure*}[t]
    \centering
    \vspace{0.0em}
    \includegraphics[width=0.95\textwidth]{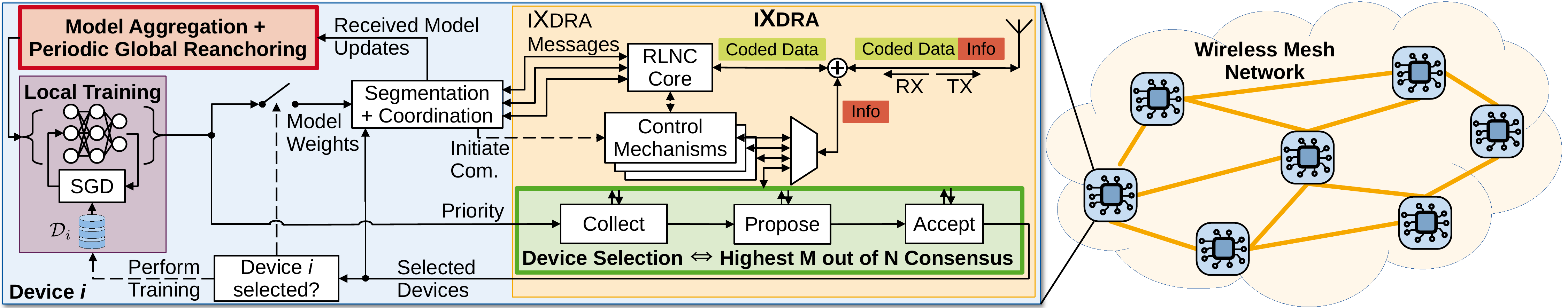}
    \caption{
        Overview of \name{}. \capt{\name co-designs \ac{fl} and communication, integrating the \ac{mixer}-inspired \acs{comm-name} protocol with a new \acf{knc} mechanism.
        It features tailored components for coordinating the \ac{fl} process.
        The \ac{x-to-all} communication pattern and \ac{knc} mechanism enable advanced device selection and model aggregation techniques from \ac{cfl}, while maintaining resilience and fault tolerance of a \acl{dfl} system.
        Thus, \name executes \ac{cfl} in a decentralized manner, combining benefits from both worlds.
    	}}
    \label{fig:design-overview}
\end{figure*}

\section{\name Design}\label{sec:design:overview}

We present \name{}, the first fault tolerant \ac{dfl} framework for ultra-low-power wireless mesh networks.
Its operation follows the common \ac{fl} schedule of %
device selection, local training, communication, and aggregation.
\cref{fig:design-overview} shows the architecture of \ac{name} in terms of %
its components and their interactions. %
We first explain %
all components of \name{} in \cref{sec:design:overview:components} and then detail the exact device operation in \cref{sec:design:overview:device-operation}.

\subsection{Architectural Components}
\label{sec:design:overview:components}

\subsubsection{Communication Subsystem}
\label{sec:design:overview:comm}

\acused{comm-name}

\Ac{name} is built on \ac{comm-name}, a novel communication protocol presented in \cref{sec:design:mixer} that enables highly efficient model broadcasting and, in parallel, coordinated device selection.
\Ac{comm-name} extends the skeleton of \ac{mixer}~\cite{Mixer}, a %
protocol that combines \ac{rlnc} with \ac{synctrans} to enable efficient %
\ac{x-to-all} data exchange in wireless mesh networks. %
From a user perspective, this part (\ac{rlnc} core in \cref{fig:design-overview}) abstracts multi-hop communication into highly reliable \ac{x-to-all} broadcast rounds\ifsavespace{}{, which allows all devices to treat the transmitted information as global knowledge}.
\name uses this concept to transmit selected model updates between all devices (\cref{fig:design-overview}).

As detailed %
in \cref{sec:background:federated-learning}, advanced device selection methods %
collect a priority metric from all \nNodes devices and %
select those \nSelectedNodes devices with the highest priorities.
To support such %
methods, \ac{comm-name} integrates a universal \emph{\acf{knc} mechanism} (green box in \cref{fig:design-overview}, detailed in \cref{sec:design:device-selection}), which avoids all-to-all metric exchange and instead determines the top \nSelectedNodes priorities using efficient in-network processing.
Based on its output, %
\name negotiates the selected devices for the next training round and assigns communication resources accordingly.
The \ac{knc} mechanism enables the use of arbitrary advanced selection algorithms in a completely decentralized and fault-tolerant manner, while guaranteeing consistent and collision-free resource assignment even amidst device failures\ifsavespace{}{ (indeed, it can compensate up to $\nNodes/2 - 1$ failing devices as long as the remaining $\nNodes/2 + 1$ devices stay connected)}.
Further, the tight integration with the \ac{mixer} skeleton allows us to exploit capacity reserves in the transmitted packets' \acl{iv} fields (\cref{fig:mixer-packet-format}) and causes almost no %
communication overhead. %

On top of \ac{comm-name}, \name contains a coordination and segmentation layer (\cref{sec:design:mixer-in-flare}) %
that manages the encapsulation and transfer of model updates in \ac{comm-name} messages as well as initiator selection to start communication rounds in a fault-tolerant manner.

\subsubsection{\Acl{lfa}}
\label{sec:design:overview:lfa}

While \ac{comm-name} essentially solves the \ac{x-to-all} communication challenge (including consistent selection of \nTx), in real-world applications there is always a remaining chance for message loss with some small probability (\eg if a selected device loses network connection during a training round, then no protocol can compensate for the lost model update).
But without remedy, lossy communication can lead to critical model drift (cf. \cref{sec:background:federated-learning}). %
In \cref{sec:experiment:messageloss}, we demonstrate that this can significantly degrade training performance, and even low message loss probabilities can have drastic effects.
To compensate for that, \name introduces a novel \ac{dfl} method called \emph{\acf{lfa}} (detailed in \cref{sec:design:lfa}),
which enhances the robustness of the \ac{fl} process %
and ensures %
stable model convergence even under moderate message loss.
\Ac{lfa} exploits the \ac{x-to-all} communication pattern established by \ac{comm-name}.
Every \plfa rounds, the selected devices forgo local training and transmit their full local models instead of condensed model updates.
The receiving---\ie \emph{all}---devices average the received models and \emph{reanchor} their local models, \ie set them to the computed mean.
Thus, model drift is always limited to be temporary and compensated with the next reanchoring cycle.
Further, \ac{lfa} is also used to restore the training state on failed devices after rejoining the network.

\subsubsection{Server-like Model Aggregation}
\label{sec:design:overview:aggregation}

The \ac{x-to-all} communication pattern realized by \ac{comm-name} and supported by \ac{lfa} ensures that eventually every device holds the same information as a central server in \ac{cfl}.
This allows all devices to perform an identical aggregation step, effectively \emph{replicating server-based aggregation across the whole network}.
Together with the consistent device selection enabled by \ac{comm-name}, this means that \name\ifsavespace{}{, in contrast to existing embedded \ac{dfl} solutions (\cref{sec:related-work:fl}),} \emph{can directly employ any aggregation method originally designed for \ac{cfl}}, which entails performance parity with server-based setups.
This includes simple averaging approaches like FedAvg as well as more advanced methods like FedOpt or AdaFedAdam %
(cf. \cref{sec:background:federated-learning})~\cite{reddi2020adaptive,ju2024accelerating}.
In this work, we %
choose FedOpt because of its high training performance under \ac{non-iid} data, but note that \name is able to \emph{replicate any aggregation method of interest in a decentralized and fault-tolerant manner}.

\subsubsection{Quantization}
\label{sec:design:overview:quantization}

\name{} uses quantization to enhance resource efficiency by changing from 32 bits per model parameter to 8 bits.
We apply it to both transmitted data and FedOpt's internal states, achieving two goals: lowering communication demands by transmitting less data, and reducing the memory footprint of the aggregation module that stores model updates from other devices and internal states, matching the model's size.
As \name{} employs established methods (uniform quantization for transmitted data and non-uniform block-wise 8-bit quantization~\cite{dettmers20228bitadam} for aggregation), we refer to \Cref{sec:appendix:quantization} for %
details and an ablation study. %

{ %

\definecolor{communicationcolor}{RGB}{255,217,47}
\definecolor{triggercolor}{RGB}{141,160,203}
\definecolor{aggregationcolor}{RGB}{102,194,165}
\definecolor{oldmodelcolor}{RGB}{179,179,179}

\setlength{\fboxrule}{0pt}
\setlength{\fboxsep}{2pt}

\newcommand{\myindent}{\hspace*{1em}}

\newcommand{\algcolorboxpar}[2]{\vspace*{-\fboxsep}\hspace*{-\fboxsep}\colorbox{#1}{\parbox{\dimexpr\linewidth-2\fboxsep}{#2}}}

\makeatletter
\newcommand{\algcolorbox}[2]{%
	{\hskip-\ALG@thistlm\vspace*{-\fboxsep}\hspace*{-\fboxsep}\colorbox{#1}{\parbox{\dimexpr\linewidth-2\fboxsep}{{\hskip\ALG@thistlm\relax {\tiny\strut} #2}}}}%
}
\makeatother

\newcommand{\mywhile}[1]{\textbf{while} #1 \textbf{do}}
\newcommand{\myif}[1]{\textbf{if} #1 \textbf{then}}
\newcommand{\myelif}[1]{\textbf{elif} #1 \textbf{then}}
\newcommand{\myelse}[0]{\textbf{else}}
\newcommand{\myendif}{\textbf{endif}}
\newcommand{\varendash}[1][5pt]{%
  \makebox[#1]{\leaders\hbox{--}\hfill\kern0pt}%
}

\begin{algorithm}[t]
	\caption{\flname{} running on device $i$.}\label{alg:overview}
    \fontsize{9pt}{9pt}\selectfont
	\begin{algorithmic}[1]
        \State $\dataset{i} \gets$ load\_dataset() \Comment{Local training data}
		\State $k\gets 0$  \Comment{Current round}
        \State $\oldparams{i}{0} \gets$ init\_model() \Comment{Local model parameters}
        \State tx\_data $\gets \emptyset$
        \State \mywhile{True}
            \State \algcolorbox{communicationcolor}{\varendash[0.1\linewidth]\textit{Communication Phase} \varendash[0.1\linewidth]} \label{line:communicationphasebegin}
            \State \algcolorbox{communicationcolor}{\myindent\sPrio[\iNode][\iRound] $\gets$ calculate\_priority() \Comment{Device selection metric}}
			\State \algcolorbox{communicationcolor}{\myindent rx\_data, dev\_sel = communication(tx\_data, \sPrio[\iNode][\iRound])} \label{line:mixerround}
			\algcolorbox{communicationcolor}{\Comment{rx\_data = $\big\{ \forall j \text{ received} : \big( \Delta\newparamsquant{j}{k}, N_j \big) \big\}$}}
            \State \algcolorbox{communicationcolor}{\myindent$k\gets k+1$, tx\_data $\gets \emptyset$} \label{line:communicationphaseend}

            \State \algcolorbox{oldmodelcolor}{\myindent\varendash[0.1\linewidth]\textit{\acl{lfa}} \varendash[0.1\linewidth]} \label{line:calculationphasebegin}
            \State \algcolorbox{oldmodelcolor}{\myindent\myif{$\mod(k,\plfa) == \plfa-1$}} \label{line:oldmodelaggregation}
            \State \algcolorbox{oldmodelcolor}{\myindent\myindent\myif{$i \in$ dev\_sel} tx\_data $\gets$ quantize($\oldparams{i}{k}$)} \label{line:sendlowfreq}
            \State \algcolorbox{oldmodelcolor}{\myindent\myindent \textbf{continue} \Comment{Do not train}}
            \State \algcolorbox{oldmodelcolor}{\myindent\myif{$\mod(k,\plfa) == 0$}}
            \State \algcolorbox{oldmodelcolor}{\myindent\myindent $\oldparams{i}{k} \gets\sum_{j\in\text{rx\_data}}\frac{1}{|\text{rx\_data}|}$dequantize($\newparamsquant{j}{k}$)} %
            \label{line:lowfrequencyaggend}

            \State \algcolorbox{oldmodelcolor}{\myindent\myelse}
            \State \algcolorbox{aggregationcolor}{\myindent\varendash[0.1\linewidth]\textit{Model Aggregation} \varendash[0.1\linewidth]} \label{line:aggregationbegin}
            \State \algcolorbox{aggregationcolor}{\myindent\myindent $N_{i, \mathrm{total}}\gets\sum_{j\in\text{rx\_data}}N_j$}
            \label{line:aggone}
            \State \algcolorbox{aggregationcolor}{\myindent\myindent $\Delta\oldparams{i}{k-1}\gets\sum_{j\in\text{rx\_data}}\big[\frac{N_j}{N_{i, \mathrm{total}}}$dequantize$(\Delta\newparamsquant{j}{k})\big]$}
            \label{line:aggtwo}
            \State \algcolorbox{aggregationcolor}{\myindent\myindent $\oldparams{i}{k} \gets$ global\_update($\oldparams{i}{k-1}$, $\Delta\oldparams{i}{k-1}$)} \label{line:fedopt}\label{line:aggregationend}

            \State \algcolorbox{triggercolor}{\myindent\varendash[0.1\linewidth]\textit{Local Training} \varendash[0.1\linewidth]}
			\State \algcolorbox{triggercolor}{\myindent\myif{$i \in$ dev\_sel}} \label{line:trigger}
			\State \algcolorbox{triggercolor}{\myindent\myindent $\newparams{i}{k+1}\gets$ local\_optimizer($\oldparams{i}{k}$)} \label{line:localopt}
            \State \algcolorbox{triggercolor}{\myindent\myindent tx\_data $\gets ($quantize($\newparams{i}{k+1} - \oldparams{i}{k}$), |$\dataset{i}$|$)$} \label{line:sendmodeldeltas}\label{line:calculationphaseend}

	\end{algorithmic}
\end{algorithm}
}

\subsection{Device Operation}
\label{sec:design:overview:device-operation}

In \name, devices work in synchronized rounds.
\Cref{alg:overview} summarizes the operation of each device in each round from a high-level perspective.
Each round \iRound consists of a communication phase (\crefrange{line:communicationphasebegin}{line:communicationphaseend}) and a computing phase (\crefrange{line:calculationphasebegin}{line:calculationphaseend}), which we discuss line by line.

\subsubsection{Communication Phase}

This phase serves two main purposes.
First, the devices that have been selected in the previous round transmit their model updates to all other devices (\cref{line:mixerround}).
Second, in parallel, all devices negotiate which of them are selected for the current round using the \ac{knc} mechanism of \ac{comm-name} (\cref{sec:design:device-selection}).
For the latter, every device calculates a priority (\cref{line:communicationphasebegin}).
\name{} does not depend on how the priority is calculated and supports arbitrary metrics (cf. \cref{sec:design:overview:aggregation}).

\subsubsection{Computing Phase -- Learning}

The computing phase follows the communication phase.
For $\plfa-1$ consecutive rounds it performs learning, %
while in every $\plfa$-th round it executes \ac{lfa}. %
In the learning %
phase, devices update their local models.
First, they aggregate the received model updates (\crefrange{line:aggregationbegin}{line:aggregationend}) using an aggregation method known from~\cite{reddi2020adaptive, acar2021federated, ju2024accelerating}. %
Specifically, each device performs a weighted average of the updates $\Delta\newparamsquant{j}{\iRound}$ received during the communication phase with weights proportional to the amount of data each device has (\crefrange{line:aggone}{line:aggtwo}).
The device then uses the resulting value $\Delta\oldparams{i}{\iRound-1}$ to update its own %
model parameters $\oldparams{i}{\iRound}$ using an originally server-based aggregation method.
In our \ac{name} implementation, we rely on FedOpt~\cite{reddi2020adaptive} with quantized internal states (cf. \cref{sec:background:federated-learning,sec:design:overview:aggregation,sec:design:overview:quantization})

Then, if device \iNode has been selected for training, it performs multiple training steps on its local data $\mathcal{D}_i$, resulting in new parameters $\newparams{i}{\iRound+1}$ (\cref{line:localopt}).
We use existing methods for training neural networks on ultra-low-power devices, such as AIfES~\cite{wulfert2024aifes}.
During the next communication round, the device will transmit the difference $\newparams{i}{\iRound+1} - \oldparams{i}{\iRound}$ to all other devices (\cref{line:sendmodeldeltas}).
The transmitted data is quantized to reduce its size, as described in \cref{sec:design:overview:quantization}.

To minimize the quantization error, \name{} transmits the parameter differences $\newparams{i}{k+1} - \oldparams{i}{k}$ instead of the full parameters $\newparams{i}{k+1}$.
Since these differences are often several orders of magnitude smaller than the parameters themselves, the quantization error relative to $\tilde{\theta}_i$ is correspondingly reduced.
This approach allows us to use fewer bits per parameter, effectively decreasing communication requirements without any loss in performance (cf. \Cref{sec:appendix:quantization} for an ablation study).%

\subsubsection{Computing Phase -- \Acl{lfa}}
\label{sec:design:lfa}

As outlined in \cref{sec:design:overview:lfa}, \name{} uses \ac{lfa} to reduce model drift caused by message loss.
When a device \iNode{} experiences message loss, its mean parameter update $\Delta\theta_i$ (Line~\ref{line:aggtwo}) deviates from those of other devices.
Consequently, when device \iNode{} updates its parameters using this $\Delta\theta_i$ (Line~\ref{line:fedopt}), its local parameter set $\theta_i$ also differs from those of other devices.\footnote{%
	Notably, transmitting the full parameters $\tilde{\theta_i}$ instead of their differences and then computing the delta (i.e., $\tilde{\theta_i} - \theta_j$) on the aggregation side does not solve the issue for the used FedOpt aggregation method, in contrast to FedAvg (neglecting that sending the full parameters instead of the differences requires more bits for transmission, making aggregation less resource efficient).
	This is because FedOpt feeds the differences into an ADAM optimizer to update the parameters.
	The resulting drift causes these differences ($\tilde{\theta_i} - \theta_j$) to become large, destabilizing ADAM and the training process.}
As models drift further apart, computed update directions $\tilde{\theta_i} - \theta_j$ become less valuable for other devices' models. %
Consequently, training eventually stalls as the update directions fed into the aggregation do not point to a common minimum.

To counteract this adverse effect, \name uses \ac{lfa}.
Every $\plfa$ rounds, devices skip local training and instead transmit and average their local models $\oldparams{i}{k}$ (Lines~\ref{line:calculationphasebegin}--\ref{line:lowfrequencyaggend}).
This periodic reanchoring sets all local models to the mean of the received models (\cref{line:lowfrequencyaggend}), preventing significant drift and enhancing \name{}'s robustness against message loss.

The hyperparameter $\plfa$ influences system performance, which we analyze in \Cref{sec:appendix:lfa}.
A lower value of $\plfa$ results in less frequent aggregations, which can slow down the overall training progress.
Conversely, a higher $\plfa$ increases the impact of message loss, as longer intervals between full model transmissions allow for greater drift.
In our experiments we empirically determined $\plfa=20$ to provide a good trade-off between robustness and speed.

We also need to account for potentially different quantization levels.
Typically, we can quantize the model differences $\newparams{i}{k+1} - \oldparams{i}{k}$ with $\qty{8}{\bit}$, but need $\qty{16}{\bit}$ for $\oldparams{i}{k}$ due to its different scale.
To maintain consistent resource consumption, fewer devices are designated to share their full local models.
We note that this reduction in transmitting devices is not critical for training performance as the goal of \ac{lfa} is to reset the system to a common state and not to advance training progress like in the other $K-1$ rounds.

Beyond that, \ac{lfa} plays a key role in rehabilitating the training state of devices that rejoin after periods of failure, as it provides full parameters on a regular basis.
To prevent devices with outdated parameters from negatively affecting the training process, their priorities $\sPrio[i][k]$ are set to zero %
until the next \ac{lfa} update occurs.

We evaluate \ac{lfa} %
in \cref{sec:experiment:messageloss}, demonstrating its effectiveness in coping with message loss.
Our results show that \name{} maintains accuracy comparable to scenarios without message loss, even under high loss probabilities.

\section{\name{} Communication Subsystem}
\label{sec:design:mixer}

This section discusses \name's communication subsystem, which integrates concepts from \ac{mixer}~\cite{Mixer}, Chaos~\cite{landsiedel2013chaos}, and \ac{wpaxos}~\cite{poirot2019paxos} into a unified protocol named \acf{comm-name}.
We present \ac{comm-name} in \cref{sec:design:mixer:background,sec:design:device-selection} and detail its integration into \name{} in \cref{sec:design:mixer-in-flare}. %

\subsection{\texorpdfstring{\Ac{mixer}}{Mixer} Skeleton}
\label{sec:design:mixer:background}

\Ac{comm-name} is based on \ac{mixer}~\cite{Mixer}, \iac{x-to-all} broadcast protocol for dynamic wireless mesh networks.
It merges concepts from \ac{rlnc} and \ac{synctrans} to efficiently \emph{broadcast batches of \nMixerMessages messages}, originating from a subset of \nTx devices ($1 \leq \nTx \leq \nNodes$), to all \nNodes devices in the network.
Essentially, \ac{mixer} resembles flooding protocols but enhances performance by overlaying all message floods using \ac{rlnc}, while leveraging \ac{synctrans} for efficient packet exchange.
In practice, %
\ac{mixer} and \ac{comm-name} transmit \texttt{XOR}-ed combinations of original messages, accompanied by a CodingVector indicating which messages have been combined (\cref{fig:mixer-packet-format}).
The \ac{rlnc} core is surrounded by control mechanisms (\cref{fig:design-overview}), which influence when to transmit or receive, and what messages to combine. %
For more details on \ac{mixer}, refer to~\cite{Mixer}; a brief overview is provided in \Cref{sec:appendix:mixer}.
\Ac{mixer} has already proved its efficiency on a testbed with 94~devices in~\cite{Mixer}. %
However, it is important to note that \emph{\ac{mixer} does not specify or control which devices transmit which of the \nMixerMessages messages}.
In contrast, \ac{comm-name} provides additional features to support the formation of message batches among the devices, as follows.

\begin{figure}[t]
	\centering
	\includegraphics[width=0.5\linewidth]{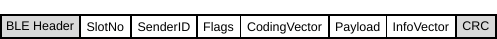}
	\caption{\Ac{mixer} and \ac{comm-name} packet format. \capt{Parts in gray are defined by the underlying \ac{ble} standard.}}
	\label{fig:mixer-packet-format}
\end{figure}

\subsection{\texorpdfstring{\Ac{comm-name}}{iXdra}}
\label{sec:design:device-selection}

As detailed in \cref{sec:design:overview:device-operation}, device selection strategies calculate the priority $\sPrio[\iNode][\iRound]$ for each device \iNode{} in training round \iRound{}, selecting the top \nSelectedNodes{} devices for training and aggregation (\cref{alg:overview}).
Consistent distributed device selection requires a mechanism that (i) identifies and disseminates the top \nSelectedNodes{} priorities among all nodes, while (ii) managing unreliable communication and node faults (e.g., not waiting indefinitely long for missing priorities).
\name{} achieves this with the help of %
\ac{comm-name}, which extends the \ac{mixer} skeleton and incorporates a novel \acf{knc} mechanism.
The tight integration %
with \ac{mixer} ensures a highly efficient operation; notably, \ac{comm-name}'s \ac{knc} mechanism incurs no additional communication overhead in the context of \name.

\subsubsection{Chaos}

We utilize the core concept of Chaos~\cite{landsiedel2013chaos}, \ie to compute a function of interest %
from all devices' inputs via in-network processing. %
The function can be %
any associative, commutative, idempotent operator.
Each device begins with its own input as partial result, transmits it to others, which merge it using the function of interest.
After enough exchanges, the final result includes all inputs.
A key element is a bitfield with \emph{progress flags}, indicating inclusion of each device's input.
While Chaos could theoretically determine a list of top \nSelectedNodes{} among \nNodes{} priorities, %
it only supports dissemination without guaranteeing reliable reception or consistent results across all devices, as required by \name{}.

\subsubsection{\Acfp{knc}}
\label{sec:design:knc}

\begin{figure}[t]
    \centering
    \includegraphics[trim=3pt 3pt 3pt 3pt]{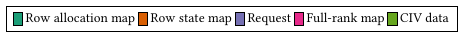}
	\par\smallskip

	\subcaptionbox{Without device selection.\label{fig:mixer-iv-noagg}}{%
 	\includegraphics[trim=3pt 3pt 3pt 3pt]{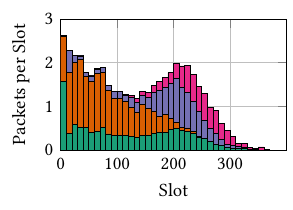}
	}
	\hfill
	\subcaptionbox{With device selection.\label{fig:mixer-iv-agg}}{%
 	\includegraphics[trim=3pt 3pt 3pt 3pt]{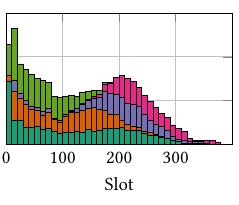}
	}
	\hfill
	\subcaptionbox{With device selection and a failed device.\label{fig:mixer-iv-agg-fail}}{%
 	\includegraphics[trim=3pt 3pt 3pt 3pt]{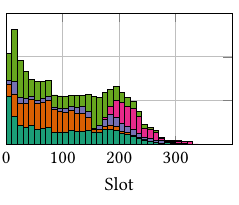}
	}

	\caption{\Ac{comm-name} \acl{iv} utilization. %
		\capt{%
			Averaged over 50~rounds with 8~devices and 81~messages per round to exchange.
			Device selection does not impair overall performance.
		}}
 	\label{fig:mixer-iv}
 \end{figure}

We construct \ac{comm-name}'s \ac{knc} mechanism from three components: an \acl{iv} extension, which is then used for priority collection, followed by a consensus algorithm.
To begin, we enhance the \ac{mixer} skeleton to enable Chaos-like functionality within the \acf{iv} of \ac{mixer} packets (\cref{fig:mixer-packet-format}), termed as \emph{\acf{civ}}.
The \ac{iv} transports varying bitfields during a \ac{mixer} round, marking device states, matrix row states, or special requests.
\Cref{fig:mixer-iv-noagg} presents a histogram illustrating the utilization of the \ac{iv} for various purposes during several exemplary rounds.
A characteristic pattern emerges from \ac{mixer}'s internal mechanisms.
Initially, packets often contain a row state map as side information to enhance request handling.
However, this phase sees few requests and thus minimal need for row state maps\ifsavespace{}{ (it just avoids wasting the \ac{iv} field)}, so there is a \ac{iv} capacity reserve.
Around slot 200 the \ac{rlnc} matrix ranks grow towards full rank, %
and more requests are issued to drive directed rank growth.
In result, devices reach full rank and transmit full-rank maps before entering smart shutdown mode and halting transmissions.
Our \ac{iv} extension adds a new \ac{civ} type to the \ac{iv} usage selection mechanism, %
while retaining the existing sophisticated transmit decision policies of \ac{mixer}.
As shown in \cref{fig:mixer-iv-agg}, this feature enables to perform the complete device selection procedure in parallel to the exchange of messages via \ac{rlnc}.
\Ac{civ} exploits the \ac{iv} capacity reserve without significantly affecting the round length or overall performance (\cref{fig:mixer-iv-agg,fig:mixer-iv-agg-fail}).

We employ \ac{civ} to execute a three-phase device selection procedure.
Phase 1, the \emph{Collect} phase, uses \ac{civ} to identify the \nSelectedNodes{} highest-priority devices, resulting in a list of device+priority pairs at each device.
Phases 2 and 3 align with the \emph{Prepare} and \emph{Accept} phases of \ac{wpaxos}~\cite{poirot2019paxos}, an efficient Chaos-based Paxos implementation for low-power wireless mesh networks.
Paxos~\cite{lamport1998paxos,lamport2001paxos}, a widely used protocol for fault-tolerant consensus, is rather complex, so we can only provide a brief summary. %
Our focus is on integrating \ac{wpaxos}' principles into \ac{comm-name}'s \ac{knc} mechanism, \revision{as explained next.
}

In Paxos, devices have roles, most importantly %
as \emph{proposers} and \emph{acceptors}.
A single device can have multiple roles.
In \name, all devices act as acceptors, while some also serve as proposers.\footnote{\Ac{comm-name} itself supports much more flexible configurations, but for ease of exposition we focus on the \name use case here.} %
Initially, all devices engage in the Collect phase to contribute to the priority list.
In the simplest case, at a certain time slot, a device may detect a complete list with all progress flags set---the \emph{final} list---and transition from Collect to Paxos mode, generating a uniquely numbered \emph{proposal} in the Prepare state.
The device sends \emph{prepare requests} to all acceptors (\ie all other devices), which recognize the proposal by responding with \emph{promises} (marked by the \ac{civ} progress flags).
Acceptors exit the Collect phase and discard their partial lists, as they know there is a final list, \ie an optimal result, available in the network.
If other devices simultaneously collect final lists and prepare proposals, acceptors prioritize the highest proposal number.
Upon receiving promises from a majority of acceptors (\ie progress flags), a proposer enters the Accept phase and sends \emph{accept requests}, including its priority list as the proposed value.
Depending on prior promises, acceptors accept or reject the proposal (again marked by progress flags).
Once accepted by the majority of acceptors (\ie progress flags), its value is \emph{learned} by all informed devices.
Paxos' logic ensures that if multiple proposals are accepted by a majority, then they propose identical values (i.e., priority lists). At the end of \iac{comm-name} round, %
each device has either learned the same list or none at all.
Very likely all devices learned the list, \ie the device selection, but if not then they will not deduce colliding \ac{rlnc} message assignments.
In the worst case some message slots remain unused, but communication does not get stuck.

Now consider a scenario where less than $\nNodes/2$ devices failed, resulting in their corresponding \ac{civ} progress flags being always zero.
Consequently, none of the remaining devices can collect a final list.
To address this, we define a fixed \emph{latest collection exit slot \sMixerColExitSlot{}}, at which all devices stop collection and switch to Paxos despite incomplete lists.
Devices then propose their partial lists, with Paxos ensuring that one is chosen (since $> \nNodes/2$ devices are alive, achieving majority is still possible).
When assigning proposal numbers, we differentiate between partial and final lists and give final lists higher numbers than partial lists.
Thus, proposers with final lists always win over those with partial lists, facilitating optimal results.\footnote{%
	With sufficiently long \ac{comm-name} rounds, it is guaranteed that eventually a proposer with a final list wins. However, it might adopt a partial list from another proposal due to Paxos' logic.
	This is highly unlikely because proposers with final lists initiate proposals much earlier--immediately upon readiness--while those with partial lists wait until the predefined latest exit slot \sMixerColExitSlot.
	Therefore, other devices recognize the existence of a final list well before potentially proposing a partial list.
}
Besides that, the different numbers allow devices to detect the availability of final lists in the network.

\subsubsection{Illustration Examples}

\begin{figure}[t]
    \centering
    \subcaptionbox{Without failing devices.\label{fig:mixer-progress-all}}{%
    \includegraphics[trim=3pt 3pt 3pt 3pt]{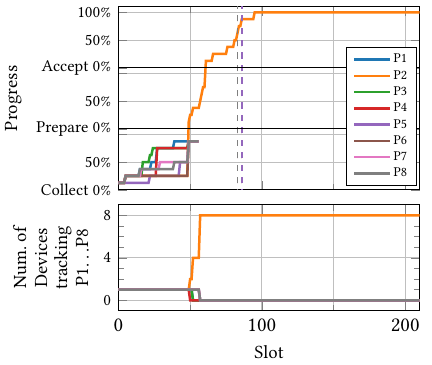}%
	}%
	\hspace{8mm}
	\subcaptionbox{With device~8 failed.\label{fig:mixer-progress-fail}}{%
    \includegraphics[trim=3pt 3pt 3pt 3pt]{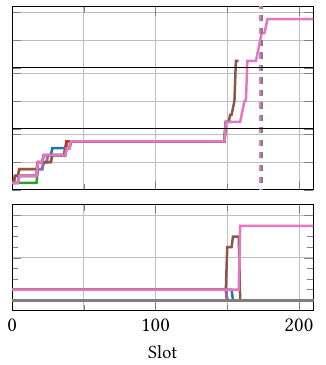}%
	}
    \caption{Device selection with and without %
    	failing devices. \capt{%
		Eight %
		devices prepare proposals P1 to P8.
		Top: Fraction %
		of set progress flags per phase, with dashed lines indicating when devices learn the proposed list.
		Bottom: Number of devices tracking each proposal\ifsavespace{}{, \ie considering it as potential winner}.
		Despite\ifsavespace{}{ device} failures, all working %
		devices reach consensus on one list.
	}}
    \label{fig:mixer-progress}
\end{figure}

To illustrate the \ac{knc} procedure, %
\cref{fig:mixer-progress} shows two exemplary rounds from \ac{comm-name} runs with 8~devices.
Initially, as seen in \cref{fig:mixer-progress-all}, all devices begin in the Collect phase and make progress.
In slot~49, device~2 detects it has a final list (\qty{100}{\percent} progress) and prepares proposal P2.
Shortly thereafter, other devices recognize P2, respond to the prepare request, and stop collecting since P2's proposer possesses the final list (indicated by the proposal number).
In slot 61, P2 reaches majority, prompting its proposer to request acceptance.
The accept request gains majority approval by slot~83.
Soon after, all devices learn the proposed value.
Around slot~100, P2's acceptance, being the sole proposal in the network, reaches \qty{100}{\percent}, leading devices to gradually halt transmission of \ac{civ} data.
This effect is illustrated in \cref{fig:mixer-iv-agg}.

In \cref{fig:mixer-progress-fail} again all devices start to collect, but none of them can reach \qty{100}{\percent} progress because device~8 failed and its data is missing.
Consequently, in slot $\sMixerColExitSlot = 146$, collection is halted for all devices as they transition to Paxos, proposing their partial lists.
As \cref{fig:mixer-iv-agg-fail} reveals, this results in an increased fraction of \acp{iv} filled with \ac{civ} data after slot 146, demonstrating the smartness of our \ac{iv} usage selection mechanism.
Two proposals P6 and P7 reach majority in preparation, but P6 is abandoned in the Accept phase.
Ultimately, P7 gains acceptance, %
allowing all devices to learn the proposed partial list.
If P6 had also reached majority in Accept, Paxos' logic would have ensured that P6 and P7 proposed identical lists.

\subsection{\texorpdfstring{\Ac{comm-name}}{iXdra} in \name}
\label{sec:design:mixer-in-flare}

Due to payload length restrictions in the underlying physical layers, such as \qty{255}{\byte} for \ac{ble}, the \ac{comm-name} message size \sMixerMessageSize{} is limited to several hundred bytes.
In contrast, \ac{fl} model updates often comprise several thousand bytes.
To address this, \name{} introduces a segmentation and coordination layer atop \ac{comm-name}.
This layer manages:
(i)~selection of \ac{comm-name} parameters like \nMixerMessages{} and \sMixerMessageSize,
(ii)~assignment of message slots to devices in each round,
and (iii)~selection of ``initiator'' devices that initiate transmission to establish the common slot grid.

\subsubsection{Message Assignment}

For large model update sizes (\mbox{$>\qty{64}{\kilo\byte}$} in our experiments), the transmission in a single \ac{comm-name} round gets inefficient because the high number of messages results in very long CodingVectors, which increase overhead in each packet %
and reduce the space available %
for %
payload. %
To avoid this effect, \name spreads transmission over multiple smaller \ac{comm-name} rounds if this is more efficient than using one large round.
Note that the amount of data to be transmitted can vary in each round, depending on the number of devices selected for training and whether \ac{lfa} data is to be transmitted or not (\cref{alg:overview}).

\subsubsection{Initiator Selection}
\label{sec:design:mixer-in-flare:initiator}

Selecting an initiator for the next \ac{comm-name} round can leverage the \ac{knc} results from the current round.
However, relying on a single initiator poses a risk of creating a single point of failure.
If the chosen initiator fails before initiating the next round, communication halts.
Fortunately, \ac{comm-name} supports multiple initiators if %
their initial time synchronization is precise enough to establish \ac{synctrans}.
This precision is not inherently guaranteed in the context of \ac{dfl} due to inevitable clock drift during long training phases. %
To address this, \name{} employs \ac{butler}~\cite{mager2022butler}, a lightweight helper protocol designed to synchronize clocks among initiators before starting %
\ac{comm-name} rounds.
For optimal resilience, \name{} utilizes \ac{comm-name}'s \ac{knc} mechanism (\cref{sec:design:device-selection}) to compile a list of $\max(\nNodes / 2, \nSelectedNodes)$ devices.
From this list, \nSelectedNodes are chosen for learning while $\nNodes / 2$ serve as initiators.\footnote{%
	For ease of exposition, in \cref{sec:evaluation} we choose the same \nSelectedNodes devices for training \emph{and} as \ac{comm-name} initiators, %
	so we do not need to distinguish these roles in the corresponding experiments.
	However, this simplification has been made only for that purpose. %
}
\revision{Thus, even if $\nNodes / 2 - 1$ devices fail, at least one initiator remains among the others.
Conversely, if \ac{knc} returns an empty list for device~\iNode, indicating no consensus due to lack of majority, the device does not initiate the next \ac{comm-name} round.
To ensure resilience against the unlikely event of a network-wide consensus failure, a device also acts as an initiator if the current round index modulo the total number of devices equals its own index.
}

\section{Evaluation}	%
\label{sec:evaluation}

{ %

\newcommand{\ra}[1]{\renewcommand{\arraystretch}{#1}}

In this section, we examine \name's performance and effectiveness in decentralized, resilient, and privacy-preserving \ac{nn} training within wireless mesh networks.
We evaluate \name using a hardware \revision{testbed with 48 ultra-low-power devices}, supplemented by simulations with controlled communication loss rates to isolate critical effects of different communication patterns.
Our key findings are:

\begin{enumerate}
	\item \name enables and demonstrates for the first time resilient \ac{dfl} on ultra-low-power \acp{mcu} connected via a multi-hop wireless mesh network \revision{with 48 devices}. %
	\item \name{} enables globally consistent training, which leads to %
	higher accuracy than the gossip approach of all existing embedded \ac{dfl} solutions (\cref{sec:related-work:fl}).
	\item Compared to %
	all-to-all model exchange, \name{}'s device selection %
	significantly lowers memory usage ($-\SI{78}{\percent}$), latency ($-\SI{89}{\percent}$), and energy consumption ($-\SI{93}{\percent}$) %
	while maintaining \revision{high} accuracy.  %
	\item \name{} maintains operation %
	even if almost \SI{50}{\percent} of the devices fail. %
	\item \name{}'s accuracy remains the same as message loss increases. %
\end{enumerate}
\ifsavespace{}{Before going into detail, we describe our experimental setup.}

\subsection{Experimental Setup}

\fakepar{Testbed}
\revision{
We conduct experiments on D-Cube~\cite{schuss17competition}, a public testbed with 48 devices deployed on two long floors of a university building at TU Graz.%
\ifsavespace{}{Originally designed for wireless networking protocol benchmark competitions,} D-Cube contains areas with high and low node densities as well as critical bottleneck connections between clusters of devices.
Each device utilizes an nRF52840 \ac{mcu} with a \qty{64}{\mega\hertz} Cortex-M4F core, \SI{256}{\kibi\byte} of \ac{ram}, and a \ac{ble} radio transceiver, which we operate in \qty{2}{\mega\bit/\second} mode at \SI{8}{\dBm} transmit power.
With these settings, D-Cube has a network diameter of 8 hops in an environment similar to hospital wards or elderly care homes.
}

\fakepar{Datasets}
\revision{
We use the widely adopted \ac{fl} benchmark FEMNIST~\cite{caldas2018leaf} and well known datasets for gesture recognition (Gestures)~\cite{wulfert2023adaptive} and human activity recognition (HAR)~\cite{iloga2021human}.
While FEMNIST acts as %
a common \ac{fl} benchmark, we consider Gestures and HAR representatives of particularly interesting tasks in application scenarios like detecting falls or identifying individuals %
requiring assistance in elderly care homes.
Due to limited experimentation time on a public, shared testbed infrastructure like D-Cube, we focus on HAR in our testbed experiments and add Gestures and FEMNIST results in simulation runs.

}
\Cref{sec:appendix:training-details} details all datasets and training hyperparameters.

\fakepar{Baselines}
\name is the first approach targeting this hardware \revision{and networking} level (\cref{sec:related-work:fl}), with no direct baselines for the complete method.
For example, the closest state-of-the-art solution (\cite{wulfert2023adaptive}, \cref{sec:related-work:fl}) lacks an implementation that supports multi-hop networks.
Nevertheless, we compare against~\cite{wulfert2023adaptive} in simulation, showcasing \name{}'s superiority over gossiping approaches.

\fakepar{Metrics} %
We evaluate \flname{} using five key metrics: accuracy, %
model mismatch, %
training duration, energy consumption, and memory usage.
Accuracy equals the percentage of correctly classified data, while
model mismatch measures %
the variance in models across devices by averaging the standard deviation of each weight. %
Duration and memory usage are directly measured.
\revision{
D-Cube does not provide continuous power consumption data. %
As a proxy, we record communication and computation durations on each\ifsavespace{}{ individual} device and scale them by separately measured average energy consumptions per phase.
}
In \cref{sec:experiments:resilience}, resilience is evaluated through (i) \emph{reception rate}, %
the ratio of received to expected model updates, %
and (ii) \emph{device consensus}, defined as the percentage of devices agreeing on correct selection.
\ifsavespace{}{We also record which devices are chosen for training and as \acs{comm-name} initiators.}

\subsection{\name versus Gossiping}
\label{sec:experiments:gossip-vs-x-to-all}

\begin{figure}[t]
    \centering
    \includegraphics[trim=3pt 3pt 3pt 3pt]{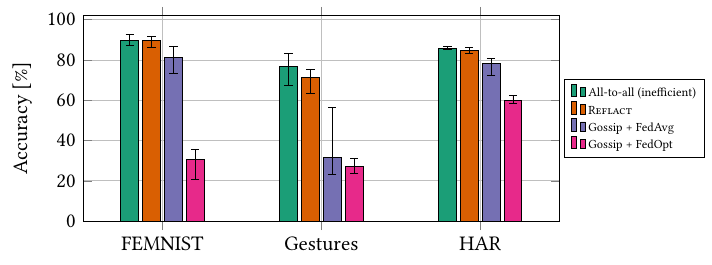}
    \caption{Influence of communication patterns on \ac{dfl} performance. %
    	\capt{The bars show mean accuracy for different datasets with %
    		minimum and maximum %
    		across 10 random seeds.
            \ac{name} outperforms gossip-based \ac{dfl} in accuracy and is close to all-to-all communication, the latter being %
            infeasible in practice due to its aggressive resource requirements. %
            }}
	\label{fig:comparison-gossip}

\end{figure}
\begin{figure}[t]
    \centering
    \includegraphics[trim=3pt 3pt 3pt 3pt]{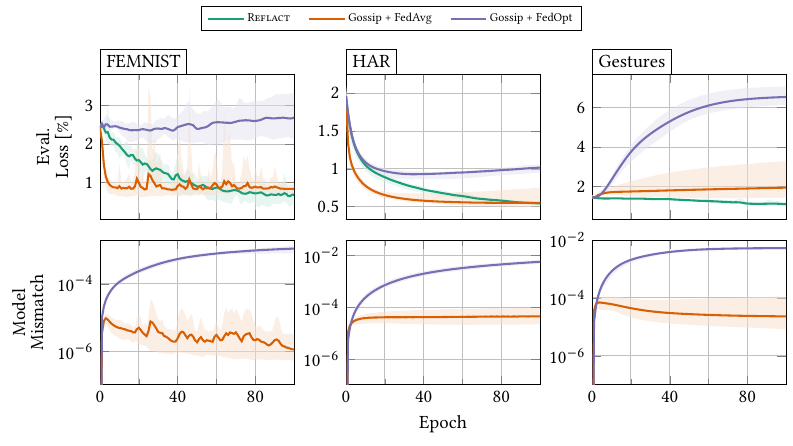}%
\caption{%
\name vs. gossip %
training progress. \capt{Lines show mean accuracy; shaded areas depict the range from minimum to maximum across 10 seeds.
\name outperforms gossip (top row) because without \ac{x-to-all} communication %
device models diverge (bottom row), leading to weaker training results (\ac{name}'s model mismatch not plotted as it is zero). %
}
}
    \label{fig:experiments:simulation:model-drift}
\end{figure}

\Cref{fig:comparison-gossip} compares the accuracy of \name %
and gossip, \ie random pairwise model exchange, used together with FedAvg~\cite{mcmahan2017fedavg} and FedOpt~\cite{reddi2020adaptive} aggregation methods (a brief introduction is provided in \cref{sec:background:federated-learning}).
The experiments are %
performed in simulations emulating perfect lossless and collision-free communication links\footnote{
	This theoretical setting is a best-case scenario for the baseline gossip approaches, which assume perfect collision-free links.
	In contrast, \name can gracefully handle lossy communication, as demonstrated in \cref{sec:experiment:messageloss,sec:experiments:resilience}.
} to isolate the effect of the fundamental data exchange strategies.
Gossip %
performs poorly with FedOpt and better with FedAvg, but in both cases worse %
than \ac{name}. %
This discrepancy arises from model drift during training, \ie %
device model weights diverge, leading to early overfitting and impaired performance (\cref{fig:experiments:simulation:model-drift}).
Drift is more pronounced for FedOpt due to updates based on model differences, whereas FedAvg averages weights directly.
These findings underline the superiority of \ac{x-to-all} broadcasting as used by %
\ac{name} over gossip communication (\cref{sec:background:federated-learning}). %

\revision{

\subsection{Influence of Device Selection on Performance and Resource Consumption}\label{sec:experiments:resource-consumption}

This section assesses \name{}'s performance and resource consumption with respect to %
the number of selected devices \nSelectedDevs.
We conduct full training runs on all $\nNodes = 48$ devices using the HAR dataset %
and evaluate %
training duration, energy %
and memory usage, and final accuracy.
We perform experiments with %
$\nSelectedDevs \in \{2, 20, 48 \}$ %
devices selected per-round, where $\nSelectedDevs=48$ represents all-to-all communication.

\fakepar{Training Duration}
\Cref{fig:experiments:hardware:har:accuracy} demonstrates that the fewer devices are selected, the lower the training duration.
While training with $\nSelectedDevs=2$ and $\nSelectedDevs=20$ converges in less than %
an hour, we estimate that all-to-all communication ($\nSelectedDevs=48$) requires over three hours.
\cref{tab:latency_energy_metrics} reveals that these latency improvements stem solely %
from communication savings.
Per-round communication latency drops from \SI{18.3}{\second} for $\nSelectedDevs=48$ %
to \SI{1.0}{\second} %
for $\nSelectedDevs=2$ (a reduction of \SI{95}{\percent}). %
In contrast, %
per-round computation latency remains constant at approximately \SI{1.2}{\second}, as device selection does not reduce local training duration.
Overall, training with $\nSelectedDevs=2$ reduces per-round latency by \SI{89}{\percent}. %

\begin{figure}[t]
    \centering
    \includegraphics[trim=3pt 3pt 3pt 3pt]{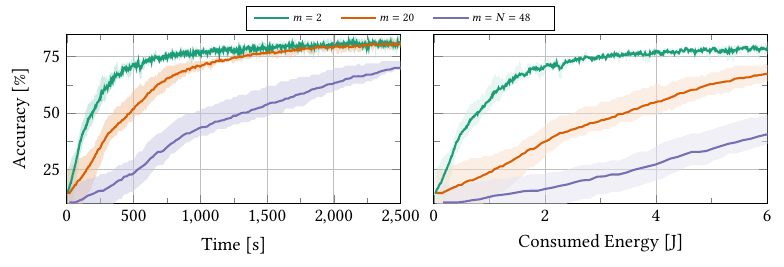}
  \caption{Effect of device selection %
  	on training duration and per-device energy consumption. \capt{%
  		Selecting suitable subsets of devices per round %
  		significantly reduces training duration and energy. The duration reduction %
  		results from decreased communication time, while computing time remains nearly constant. %
  		Energy savings are achieved in both, communication and computing, resulting in even higher reduction ratios. %
	}}
  \label{fig:experiments:hardware:har:accuracy}
\end{figure}

\fakepar{Energy}
\Cref{fig:experiments:hardware:har:accuracy} shows %
energy consumption during training.
Selecting fewer devices substantially reduces the energy required to achieve a given %
accuracy.
For example, training with $\nSelectedDevs=2$ converges with less than \SI{6}{\joule}, whereas training with $\nSelectedDevs=20$ and $\nSelectedDevs=48$ does not even begin to plateau with this energy budget. %
\Cref{tab:latency_energy_metrics} analyzes energy %
per training round in more detail.
Device selection reduces energy usage not only for communication but also for computing, as devices train the \ac{nn} less frequently.
Specifically, reducing $\nSelectedDevs$ from 48 to 2 decreases communication energy by \SI{93}{\percent} %
and computing energy by \SI{90}{\percent}. %
Altogether, per %
round energy drops from \SI{130.92}{\milli\joule} for $\nSelectedDevs=48$ to \SI{8.98}{\milli\joule} for $\nSelectedDevs=2$ (-\SI{93}{\percent}).

\begin{figure}[t]
    \centering
    \includegraphics[trim=3pt 3pt 3pt 3pt]{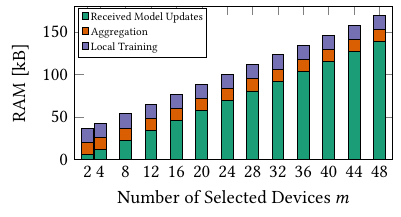}
    \caption{Memory consumption of \flname{} training on HAR as a function of the number of selected devices~\nSelectedDevs %
    with quantization.
    \capt{Memory for local training and aggregation remains constant, while it increases linearly with~\nSelectedDevs{} for received model updates $\Delta\newparamsquant{j}{k}$.
	}}
  \label{fig:experiments:memory}
\end{figure}

\fakepar{Memory}
\Cref{fig:experiments:memory} shows that device selection significantly reduces \flname's memory consumption.
The space needed for local training and aggregation (e.g., ADAM's internal states, $\Delta\oldparams{i}{k-1}$ and $\oldparams{i}{k}$) remains constant,
but the space needed for storing received model updates $\Delta\newparamsquant{j}{k}$ scales linearly with \nSelectedDevs and quickly dominates the RAM requirements.
Consequently, reducing the number of selected devices from $m=48$ to $m=2$ reduces memory usage by \SI{78}{\percent}. %

\fakepar{Accuracy}
We observe a trade-off between resource efficiency and accuracy.
While training with $\nSelectedDevs=2$ converges faster and consumes much less energy and memory, the training accuracy over time is smoother with more devices, as the gradient estimated each round is derived from a larger pool of devices.

\begin{table}[t]
  \centering
  \caption{Latency and mean per-device energy consumption per training round. \capt{Percentages in parantheses are with respect to the first row, which represents the all-to-all case.}}
  \begin{tabular}{lccc}
    \toprule
    $m$ & Communication & Computing & Total \\
    \multicolumn{4}{c}{\hrulefill\quad Latency (\si{\second})\quad\hrulefill} \\
    48 & 18.26 \hphantom{($+\SI{10.0}{\percent}$)} & 1.24 \hphantom{($+\SI{10.0}{\percent}$)} & 19.50 \hphantom{($+\SI{10.0}{\percent}$)} \\
    20 & \hphantom{0}5.50 ($-\SI{69.9}{\percent}$) & 1.28 ($+\SI{3.0}{\percent}$) & \hphantom{0}6.78 ($-\SI{65.2}{\percent}$) \\
    2 & \hphantom{0}0.98 ($-\SI{94.6}{\percent}$) & 1.19 ($-\SI{4.4}{\percent}$) & \hphantom{0}2.17 ($-\SI{88.9}{\percent}$) \\
    \multicolumn{4}{c}{\hrulefill\quad Energy (\si{\milli\joule})\quad\hrulefill} \\
    48 & 119.27 \hphantom{($+\SI{10.0}{\percent}$)} & 11.65 \hphantom{($+\SI{10.0}{\percent}$)} & 130.92 \hphantom{($+\SI{10.0}{\percent}$)} \\
    20 & \hphantom{0}43.95 ($-\SI{63.1}{\percent}$) & \hphantom{0}5.46 ($-\SI{53.1}{\percent}$) & \hphantom{0}49.42 ($-\SI{62.3}{\percent}$) \\
    2 & \hphantom{00}7.81 ($-\SI{93.5}{\percent}$) & \hphantom{0}1.17 ($-\SI{90.0}{\percent}$) & \hphantom{00}8.98 ($-\SI{93.1}{\percent}$) \\
    \bottomrule
  \end{tabular}
  \label{tab:latency_energy_metrics}
\end{table}

Our experiments demonstrate that \name{} can train \acp{nn} in ultra-low-power wireless multi-hop networks.
The ability to restrict the number of devices and consistently select suitable subsets for each training round is critical for time- and energy-efficient training.
As a result, \ac{name} is the first solution that enables scalable \ac{dfl} in ultra-low-power applications.

} %

\subsection{Resilience against Device Failures}
\label{sec:experiments:resilience}

\revision{
To assess \name{}'s resilience against device failures, we conduct experiments where we force varying devices into sleep mode at certain points in time and reboot them after a fixed period, thereby mimicking %
temporary power outages.
To rigorously test resilience, devices are made to fail in the middle of \iac{comm-name} round.
We perform these experiments on a well connected cluster of $\nNodes = 8$ devices and set $\nSelectedDevs = \nNodes/2 = 4$.\footnote{
	Beyond providing better visibility in \cref{fig:experiments:hardware:har:nodefailures}, using a well connected cluster ensures that the sub-network of non-failed devices is always connected, which is a prerequisite to investigate \name's fault tolerance up to the limit.
	If failure of %
	$\nNodes/2 - 1$ devices would break the remaining network into unconnected partitions, then cooperation of all nodes would be impossible at all.
	Regarding \name, all partitions would consist of less than $\nNodes/2 + 1$ nodes, rendering it impossible to make a majority decision (see \cref{sec:design:device-selection}).
}%
}
\begin{figure}[t]
    \centering
    \begin{subfigure}[b]{0.99\linewidth}
    \includegraphics[trim=3pt 3pt 3pt 3pt]{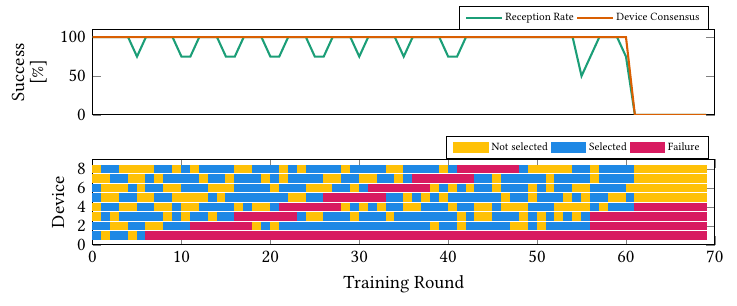}
  \end{subfigure}
  \caption{
Behavior under device failures.
\capt{For $\nNodes=8$ devices with $\nSelectedDevs=4$. Top: Ratio of received to transmitted model updates and percentage of devices aware of the accepted device selection proposal.
Bottom: Device failure events and corresponding selections. Despite each device failing at least once, communication remains stable, consistently selecting four devices and proving that \name{} has no single point of failure.
    }}
  \label{fig:experiments:hardware:har:nodefailures}
\end{figure}

\Cref{fig:experiments:hardware:har:nodefailures} illustrates the outcome of our experiment.
Initially, devices are sequentially forced to fail such that at most three devices are offline simultaneously.
During this phase, the remaining devices reliably maintain operation, always selecting four among themselves, and retain a device consensus of \SI{100}{\percent}.
Communication remains highly reliable, except the round where failures begin and in the subsequent round because if a device is already scheduled or has already been selected inside the round where it fails, its data is not received.
As each device fails at least once, this experiment demonstrates that there exists no single point of failure.

In a final stress test, we cause four out of the eight devices to fail simultaneously.
Since this exceeds this setup's tolerable threshold of $\nNodes/2 - 1 = 3$ failing devices, the system %
collapses, and communication halts as intended (\cref{sec:design:mixer-in-flare:initiator}).

The experiment validates that \name{} tolerates up to $\nNodes/2 - 1$ out of \nNodes devices failing.
This resilience is achieved through a fully decentralized \ac{fl} architecture based on our novel \ac{comm-name} protocol, whose \ac{knc} mechanism plays a pivotal role for selecting initiators and maintaining uninterrupted communication despite device failures.

\subsection{Effect of \texorpdfstring{\Acl{lfa}}{Periodic Global Reanchoring}}
\label{sec:experiment:messageloss}

\revision{

As precise and reproducible message loss settings are difficult to reproduce on the testbed, due to uncontrollable environmental effects (\eg{} interference from co-located wireless networks or appliances such as microwaves), we conduct simulations to evaluate the behavior of \ac{name} for different message loss probabilities.
The simulations were performed with message loss probabilities ranging from \SI{0}{\percent} to \SI{10}{\percent}, both with \ac{lfa} enabled and disabled, and 10 random seeds each, to thoroughly assess its effectiveness, using a network size of $\nNodes=20$.

As can be seen in \cref{fig:experiments:simulation:lowfrequencyaveraging}, omitting \ac{lfa} leads to a significant decline in accuracy. This adverse effect is primarily due to drifts in the local models.
By incorporating \ac{lfa}, we effectively mitigate the drift issue. %
Consequently, as shown in \cref{fig:experiments:simulation:lowfrequencyaveraging}, thanks to \ac{lfa}, \name{} maintains high accuracy even at elevated message loss probabilities.
Hence, \ac{lfa} is an essential component in \name{} to maintain accuracy under unreliable wireless communication.
}

\begin{figure}[t]
    \centering
    \includegraphics[trim=3pt 3pt 3pt 3pt]{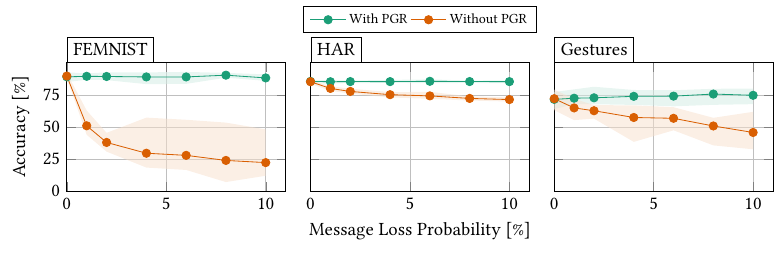}
    \caption{Effect of \acf{lfa}. \capt{
        \ifsavespace{}{Training %
        	with varying message loss probabilities.}
        Lines: mean accuracy; shaded areas: min--max over 10 seeds. \Ac{dfl} without \ac{lfa} results in significantly reduced accuracy, whereas \ac{lfa} maintains high accuracy.
        }}
    \label{fig:experiments:simulation:lowfrequencyaveraging}
\end{figure}

}

\section{Conclusion}

This paper presents %
\name{}, a new %
architecture %
for fault-tolerant %
\ac{fl} on ultra-low-power devices within dynamic wireless mesh networks.
Our work %
includes the first hardware implementation of \ac{dfl} on 48 %
such devices connected via an 8-hop network.
At the heart %
of \name{} %
is \acs{comm-name}, a novel \ac{x-to-all} protocol with %
\iac{knc} consensus mechanism, enabling the transfer %
of \ac{cfl}'s aggregation and device selection methods to a distributed setting.
We further stabilize training under message loss via a new method called \ac{lfa}.

Our experimental results demonstrate that \name{} %
surpasses gossip-based \ac{dfl} and matches the performance of \ac{cfl}.
Compared to simplistic approaches, %
its globally consistent over-the-air device selection %
significantly accelerates training while reducing memory and energy consumption.
Remarkably, \ac{name} maintains functionality even when almost half of the %
devices fail and under up to \SI{10}{\percent} message loss.

Currently, \name uses synchronous \ac{fl} for homogeneous networks.
Future work could enhance its capabilities to support asynchronous \ac{fl} in heterogeneous environments with diverse resource constraints and workloads.
\revision{
To this end, %
slower devices could conduct local training over multiple rounds and just signal no communication need during these.
The aggregation step would then incorporate their delayed updates using suitable asynchronous \ac{fl} aggregation methods~\cite{nguyen2022federated, miao2023robust, zang2024efficient}, which is straightforward given \ac{name}'s flexibility.
}

\begin{acks}
We thank the D-Cube team for generously granting us extended access to their testbed, enabling us to conduct experiments beyond the standard time limit.

This work was supported by the German Research Foundation (DFG) within the priority program 1914 (project number 315036061) and within the Emmy Noether project NextIoT (ZI 1635/2-1), and by the LOEWE initiative (Hesse, Germany) within the emergenCITY center (LOEWE/1/12/519/03/05.001(0016)/72).
Additional support was provided by the German Federal Ministry of Research, Technology and Space (BMFTR) through the Robotics Institute Germany (RIG).
The authors gratefully acknowledge the computing time provided to them at the HR Center NHR4CES at RWTH Aachen University (p0021919).
\end{acks}

\bibliographystyle{ACM-Reference-Format}
\bibliography{references}

\appendix

\section{Training Details}\label{sec:appendix:training-details}
\subsection{Datasets}
FEMNIST~\cite{caldas2018leaf} is a benchmark dataset for \ac{fl} that features handwritten digits (1-9) contributed by multiple writers, akin to the well-known MNIST dataset~\cite{deng2012mnist}.
\sloppy{
To simulate realistic \ac{non-iid} conditions, we assign data from different writers to different devices.
}
The Gestures dataset~\cite{wulfert2023adaptive} contains accelerometer data from individuals performing rock, paper, and scissors gestures.
The task is to classify the gesture. We achieve non-\ac{iid} data by assigning different gesture classes to different devices.
HAR~(Human Activity Recognition)~\cite{iloga2021human} comprises accelerometer data from 30 individuals performing six activities (e.g., sitting, standing, walking).
We allocate data from different %
individuals to different devices %
for a non-\ac{iid} distribution.

\subsection{Hyperparameters}
The \ac{nn} has \textit{3} hidden layers with 128 neurons each for FEMNIST,
\textit{1} hidden layer with 30 neurons for HAR,
and \textit{3} hidden layers with 45 neurons each for Gestures.
Following the theoretical analysis in~\cite{reddi2020adaptive}, we scale the local learning rate inversely proportional to the number of batches used in each local training step and set the learning rate of the global ADAM optimizer proportional to the square root of that number.
The global learning rate is set to $0.001$ for a single batch, and the local learning rate is $0.001$ for one batch.
We use $20$ batches per local training step.

\subsubsection{Hyperparameters of gossip}
For the gossip approach, we randomly sample positions of nodes and then add links from each node to a random number of the closest nodes.
We ensure that the graphs are strongly connected, we resample in case they are not.
Nodes that have a direct link are considered neighbors.
We train with a higher learning rate of $0.02$ that we determined via grid search.

\section{Quantization in \name{}}
\label{sec:appendix:quantization}
Here, we shortly describe our quantization strategies and demonstrate they do not hurt performance.

\subsection{Implementation Details}
We quantize both transmitted data and internal states of the ADAM optimizer.

For transmitted data, \name{} uses scaled uniform quantization.
Every transmitted tensor is divided by its greatest element and then rescaled and rounded to the range representable by our chosen bit width.
The quantized update is transmitted together with the scaling factor.
At the receiver, the update is dequantized by multiplying the quantized value with the scaling factor.

FedOpt uses an ADAM optimizer for aggregation.
Its internal states, each matching the size of the model itself, can lead to significant memory consumption.
To address this issue, we quantize these states by adopting the method introduced by Dettmers et al.~\cite{dettmers20228bitadam}, who developed a novel non-uniform block-wise 8-bit quantization technique for ADAM optimizers.
\name{} applies this method directly to quantize FedOpt. %

8-bit ADAM employs a special non-uniform quantization method called dynamic-tree quantization, which improves accuracy for smaller values.
It combines this with block-wise quantization by dividing each tensor into smaller blocks (in our case, blocks of size 256) and computing a separate scaling factor for each block.
This approach not only enhances the precision of quantization but also reduces memory usage during quantization by splitting the entire %
update into manageable blocks.

\newcommand{\ra}[1]{\renewcommand{\arraystretch}{#1}}
\begin{table}[h]
    \newcommand{\cmark}{\textcolor{black!80!black}{\ding{51}}}%
    \newcommand{\xmark}{\textcolor{black!80!black}{\ding{55}}}%
    \caption{Effect of Quantization}
    \label{tab:quantization}
    \fontsize{8pt}{8pt}\selectfont
    \centering
    \begin{tabular}{@{}cccccc@{}} %
    	\toprule
        \makecell{Quantized\\Communication}&\xmark&\cmark&\cmark&\cmark\\[2mm]
        \makecell{Quantized\\Global Update}&\xmark&\xmark&\xmark&\cmark\\[2mm]
        \makecell{Transmitting\\Parameter\\Differences}&\cmark&\xmark&\cmark&\cmark\\[2mm]
        \midrule
        FEMNIST&$\SI{89.27}{\percent}\begin{smallmatrix}\\+\SI{2.26}{\percent}\\-\SI{5.19}{\percent}\end{smallmatrix}$&$\SI{88.33}{\percent}\begin{smallmatrix}\\+\SI{2.63}{\percent}\\-\SI{2.89}{\percent}\end{smallmatrix}$&$\SI{89.41}{\percent}\begin{smallmatrix}\\+\SI{1.55}{\percent}\\-\SI{2.09}{\percent}\end{smallmatrix}$&$\SI{89.01}{\percent}\begin{smallmatrix}\\+\SI{3.92}{\percent}\\-\SI{3.34}{\percent}\end{smallmatrix}$\\
        HAR&$\SI{84.81}{\percent}\begin{smallmatrix}\\+\SI{0.80}{\percent}\\-\SI{2.02}{\percent}\end{smallmatrix}$&$\SI{38.48}{\percent}\begin{smallmatrix}\\+\SI{8.94}{\percent}\\-\SI{4.33}{\percent}\end{smallmatrix}$&$\SI{84.29}{\percent}\begin{smallmatrix}\\+\SI{1.22}{\percent}\\-\SI{0.47}{\percent}\end{smallmatrix}$&$\SI{85.00}{\percent}\begin{smallmatrix}\\+\SI{0.52}{\percent}\\-\SI{1.74}{\percent}\end{smallmatrix}$\\
        Gestures&$\SI{72.50}{\percent}\begin{smallmatrix}\\+\SI{7.20}{\percent}\\-\SI{9.32}{\percent}\end{smallmatrix}$&$\SI{27.41}{\percent}\begin{smallmatrix}\\+\SI{6.20}{\percent}\\-\SI{5.50}{\percent}\end{smallmatrix}$&$\SI{72.43}{\percent}\begin{smallmatrix}\\+\SI{6.68}{\percent}\\-\SI{8.43}{\percent}\end{smallmatrix}$&$\SI{72.43}{\percent}\begin{smallmatrix}\\+\SI{3.86}{\percent}\\-\SI{9.02}{\percent}\end{smallmatrix}$\\
        \bottomrule
    \end{tabular}
\end{table}

\subsection{Effect of Quantization on Training Accuracy}
\label{sec:experiment:quantization}

To investigate the impact of quantization on \flname{}'s performance, we conduct simulations under various settings with 10 random seeds each (\cref{tab:quantization}).
In these experiments quantized values use 8-bit precision, while non-quantized values use 32-bit precision.

Our experiments show that quantizing the transmitted data preserves accuracy comparable to that of transmitting non-quantized data.
This effectiveness is due to our strategy of transmitting model parameter differences, $\Delta\newparams{i}{k}$, which minimizes the impact of quantization errors.
To illustrate this point, we also simulate transmitting the entire model parameters in 8-bit precision $\newparams{i}{k}$ (second column in \cref{tab:quantization}).
This scenario has a significant reduction in accuracy due to substantial quantization errors relative to the model updates.
These results highlight the advantage of transmitting parameter differences to mitigate the adverse effects of quantization.

Moreover, \flname{} applies quantization to the states of the ADAM optimizer during the global update phase. As shown in the last column of \cref{tab:quantization}, \flname{} maintains high accuracy, allowing us to reduce memory consumption without sacrificing performance.

\section{Influence of Period \plfa on \texorpdfstring{\ac{lfa}}{PGR}}
\label{sec:appendix:lfa}

\begin{figure}[t]
    \centering
    \includegraphics[trim=3pt 3pt 3pt 3pt]{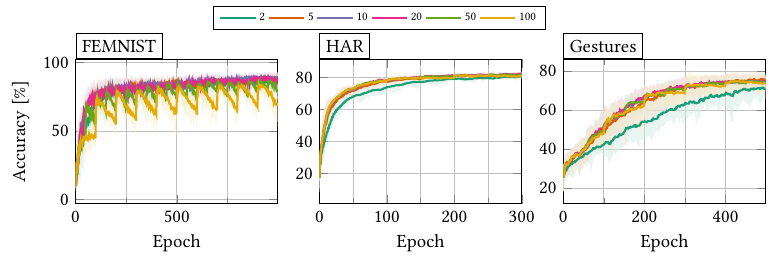}%
\caption{%
Effect of the \acs{lfa} period on training accuracy. \capt{Lines show mean accuracy; shaded areas depict the range from minimum to maximum across seeds. The legend indicates the \ac{lfa} period \plfa.
For low values of \plfa, training progress slows down, while too high values lead to increased model drift which diminishes training performance until the model is reanchored.
}
}
    \label{fig:experiments:lfa-period}
\end{figure}

\Cref{fig:experiments:lfa-period} illustrates the effect of varying the period \plfa under a message loss probability of \SI{1}{\percent}.
At low values, training converges more slowly because \ac{name} reanchors the models too frequently, a phenomenon particularly evident in the HAR and Gestures datasets.
Conversely, high values lead to poor performance, especially on FEMNIST, due to excessive model drift. This drift causes a decline in accuracy that is only mitigated upon reanchoring, resulting in a sawtooth-like curve for FEMNIST and a step-like curve for Gestures.
Nevertheless, performance remains consistent across a broad range of values ($\sim10-50$), demonstrating robustness to this hyperparameter.

\section{\texorpdfstring{\Ac{mixer}}{Mixer} Operating Principle}
\label{sec:appendix:mixer}

{ %

\newcommand*{\mat}[1]{\ensuremath{\mathbf{#1}}}

\Ac{mixer}~\cite{Mixer} is \iac{x-to-all} broadcast protocol for dynamic wireless mesh networks.
Its operating principle is best explained as an extension of network flooding.
Assume a set of \nMixerMessages messages is to be exchanged between \nNodes nodes.
With sequential flooding this requires \nMixerMessages floods of duration $T$, where $T$ is the time needed to flood a single message.
In wireless networks multiple devices can overhear a transmission. This effect can be exploited by flooding protocols to minimize $T$, as long as destructive collisions of concurrent transmissions can be mitigated.
The latter is possible by taking advantage of %
specific physical effects related to the used modulation schemes, particularly with those employed in low-power communication standards like IEEE~802.15.4 or \ac{ble}~\cite{Leentvaar1976}.
Based upon \acf{synctrans}, %
flooding protocols like Glossy~\cite{Glossy} can achieve nearly minimal $T$ in practice.
However, %
the scaling with factor $T$ is suboptimal when \nMixerMessages grows.
By combining \ac{synctrans} with \ac{rlnc}, \ac{mixer} %
improves the scaling towards $O(\nMixerMessages + T)$ with increasing \nMixerMessages.

To this end, communication is organized in rounds, which are subdivided into %
time slots to establish a dense grid of synchronous transmissions during each round.
Rounds are independent of each other, and each round is intended for dissemination of \nMixerMessages messages.
Mathematically, %
per round each \ac{mixer} node maintains a system of linear equations
$
	\mat{P} = \mat{C} \, \mat{M}
$
with \mat{M} denoting a matrix \ifsavespace{of}{that contains the} \nMixerMessages original messages, \mat{C} a matrix with random coefficients, and \mat{P} the transmitted and received payloads, which equal random linear combinations of the original messages.
The rows of \mat{C} are referred to as %
\emph{coding vectors}, they are transmitted together with the corresponding payloads (rows of \mat{P}), see Figure 3 in the paper.
Transmitters transmit sums of rows from \mat{P} and \mat{C}, while receivers collect the received combinations in \mat{P} and \mat{C} until \mat{C} reaches full rank.
At this point a node can solve the system of equations and reconstruct (decode) all \nMixerMessages original messages in \mat{M}.
All computations are performed over the finite field GF(2), so each coding coefficient can be stored in a single bit.

In simple terms, %
the transmission of linear combinations of messages allows \ac{mixer} to \emph{overlay} multiple floods to improve performance.
Several questions arise, especially when should a node send or listen, and which matrix rows should a transmitter combine.
Indeed, a purely random approach performs unsatisfactory~\cite{Mixer}, and \ac{mixer} implements a number of advanced techniques to achieve its outstanding performance.
We do not go into more details here, the interested reader is referred to~\cite{Mixer,mager2022predictivetriggering}.

} %

\end{document}
\endinput